%% file: main.tex
\documentclass[12pt,letterpaper]{article}
\usepackage[textwidth=6in,textheight=8.5in,headheight=16pt]{geometry}
\usepackage{amsmath,amsthm,graphicx,xcolor,fancyhdr,algorithm}
\usepackage[round,authoryear]{natbib}
\usepackage[T1]{fontenc}

\usepackage{amssymb,booktabs,capt-of,colortbl,needspace}
\usepackage[noend]{algpseudocode}
\usepackage{float}
\floatstyle{ruled}
\newfloat{protocol}{tbp}{lop}
\floatname{protocol}{Protocol}
\newtheorem{auxassumption}{Assumption}

\newcommand{\papertitle}{Asymptotically Optimal Gaussian Bandits\\with Adaptive Corruption}
\newcommand{\papershorttitle}{Gaussian Bandits with Adaptive Corruption}

\AtBeginDocument{\hypersetup{hypertexnames=false}}
\usepackage[colorlinks=true,allcolors=blue]{hyperref}
\hypersetup{pdftitle={Asymptotically Optimal Gaussian Bandits with Adaptive Corruption}}
\newtheorem{theorem}{Theorem}
\newtheorem{lemma}[theorem]{Lemma}
\newtheorem{proposition}[theorem]{Proposition}
\newtheorem{corollary}[theorem]{Corollary}
\newenvironment{keywords}{\par\smallskip\noindent\textbf{Keywords: }\ignorespaces}{\par}
\newcommand{\floatconts}[3]{#2\label{#1}#3}
\title{\bfseries\papertitle}
\author{%
  Tianyuan Jin\qquad Hanbin Zhou\\[8pt]
  \small Data Science and Analytics Thrust\\
  \small The Hong Kong University of Science and Technology (Guangzhou)%
}
\date{}
\begin{document}
\maketitle
\begingroup
  \renewcommand{\thefootnote}{}
  \makeatletter
  \renewcommand{\@makefntext}[1]{\noindent#1}
  \makeatother
  \footnotetext[0]{Authors are listed in alphabetical order.\newline
    Emails: \texttt{tianyuanjin@hkust-gz.edu.cn} and
    \texttt{hanbin.zhou@connect.hkust-gz.edu.cn}.}
\endgroup
\vspace{-1em}
\begin{abstract}
We study multi-armed bandits under adaptive adversarial corruption, where an adversary observes the past and can shift each arm's mean by a bounded amount before the learner acts. Classical asymptotically optimal algorithms such as KL-UCB and Thompson sampling are fragile under reward corruption, while existing corruption-robust guarantees fall short of the optimal asymptotic constant. To address this, we introduce Pairwise Evidence Sampling (\textsc{PES}), an anytime meta-algorithm that uses a robust base algorithm to choose a reference arm and pairwise evidence to guide exploration. The base algorithm need only guarantee stopping-time regret logarithmic in the number of pulls and linear in the corruption.

Let $C_T$ be the sum over rounds of the maximum absolute corruption across arms. On every fixed instance with a unique best arm $i^\star$ and gaps $\Delta_i$, \textsc{PES} achieves expected regret at most $\sum_{i\ne i^\star}2\log T/\Delta_i+O(\mathbb E C_T+\log\log T)$ without knowing $C_T$. It recovers the exact Lai--Robbins constant when $\mu_{i^\star}<1$ and $\mathbb E C_T=o(\log T)$. For algorithms with logarithmic clean regret, any uniform linear corruption bound with an attack-independent logarithmic remainder requires a coefficient of at least $2$, even for two arms.
\end{abstract}

\begin{keywords}
Gaussian bandits, adaptive corruption, asymptotic optimality, randomized exploration
\end{keywords}

\section{Introduction}\label{sec:introduction}

Since the seminal work of \citet{lai1985}, designing asymptotically optimal algorithms has been a central objective in stochastic bandit research. A long line of work has developed algorithms that attain the exact instance-dependent leading constant in logarithmic regret, including KL-UCB \citep{garivier2011,cappe2013} and Thompson sampling \citep{kaufmann2012,korda2013}.

Such asymptotic optimality, however, can be fragile under adversarial reward corruption. By altering rewards after observing the chosen arm, an adversary can induce UCB or Thompson sampling to play a suboptimal arm for all but $o(T)$ rounds at sublinear cost \citep{jun2018,zuo2024}. Even an adversary that never observes the learner's actions can induce linear regret in both algorithms \citep{xu2021}.

A complementary line of work develops algorithms whose regret scales with the amount of corruption \citep{lykouris2018,gupta2019,xu2026}.
Meanwhile, advances in best-of-both-worlds (BOBW) algorithms have yielded logarithmic gap-dependent regret bounds with an additional corruption-dependent penalty \citep{zimmert2021}.
However, even in the absence of corruption, these guarantees fall short of recovering the exact Lai--Robbins constant. This leaves open the following question.

\begin{center}
\itshape
Can asymptotic optimality survive adaptive corruption?
\end{center}

\subsection{Contributions}

We answer this question affirmatively for unit-variance Gaussian bandits with adaptive corruption. We introduce Pairwise Evidence Sampling (\textsc{PES}), an anytime meta-algorithm that requires no knowledge of the corruption budget. Our contributions are three-fold.
\begin{itemize}
\item \textbf{Asymptotic optimality under adaptive corruption.}
Fix a base algorithm satisfying Assumption~\ref{ass:aux}. For every instance with a unique best arm $i^\star$ and every adaptive adversary, \textsc{PES} satisfies
\[
 R_T \le \sum_{i\ne i^\star}\frac{2\log T}{\Delta_i}
       + O(\mathbb E C_T)
       + O\!\left(\sum_{i\ne i^\star}\frac{1}{\Delta_i}
          \log\!\left(\frac{eK\log(eT)}{\Delta_i}\right)\right),
\]
where $\Delta_i=\mu_{i^\star}-\mu_i$ and $C_T$ is the sum over rounds of the maximum absolute corruption across arms (Theorem~\ref{thm:explicit}). We prove a matching lower bound on the leading term when $\mu_{i^\star}<1$ and $\mathbb E C_T=o(\log T)$. Thus \textsc{PES} attains the exact Lai--Robbins constant even under adaptive corruption (Corollary~\ref{cor:asymptotic}).

\item \begingroup\setlength{\emergencystretch}{2em}
\textbf{A black-box reduction to corruption-robust learning.}
We show that asymptotically optimal exploration can be separated from the design of cor\-rup\-tion-robust algorithms. For every anytime bandit algorithm satisfying the stopping-time regret guarantee in Assumption~\ref{ass:aux}, our reduction recovers the exact Gaussian leading constant while preserving linear dependence on expected corruption. In particular, the base algorithm need not be asymptotically optimal. We instantiate the reduction with a variant of Tsallis-INF that uses only reward signs. This information restriction alone prevents the base algorithm from attaining the Gaussian lower bound on all clean instances (Appendix~\ref{app:tsallis-gaussian}).\par\endgroup

\item \textbf{The price of corruption.}
When expected corruption grows faster than $\log T$, the corruption penalty becomes the leading term in the regret bound. This raises the question of how small its coefficient can be. We show that, without corruption side information, any uniform regret guarantee of the form $R_T\le \kappa\,\mathbb E C_T+O_\mu(\log T)$ requires $\kappa\ge 2$, even for two arms and deterministic oblivious corruption (Proposition~\ref{prop:necessary}). Determining whether this lower bound is attainable may be of independent interest.
\end{itemize}

Table~\ref{tab:regret-comparison} compares our regret bounds and asymptotic guarantees with those of prior work across corruption models.

\subsection{Related work}\label{sec:related}

\paragraph{Asymptotic Optimality.}
For Gaussian rewards with known variance, both KL-UCB and Thompson sampling attain the lower bound of \citet{lai1985} under i.i.d. sampling \citep{garivier2011,cappe2013,korda2013}. This optimality in expectation can coexist with heavy regret tails \citep{fan2025fragility}. In concurrent work, \citet{ramdas2026} characterizes attainability of the Burnetas--Katehakis bound through the rate at which a two-arm test accumulates evidence under i.i.d. sampling. Our analysis asks how to preserve the Gaussian information rate when the adversary can adapt to past comparisons.

\paragraph{Adversarially corrupted stochastic bandits.}
In the bounded-reward model of \citet{lykouris2018}, the adversary observes the reward vector before corrupting it but does not observe the current action. BARBAR incurs an additive $O(KC)$ corruption penalty \citep{gupta2019}, and BARBAT removes the factor $K$ \citep{hu2025barbat}. \citet{xu2026} study robust Thompson sampling against an adversary that observes the chosen arm before altering its reward. In our model, the adversary commits to a corruption vector before either the action or the Gaussian noise is realized. Under sublogarithmic expected corruption, the clean Gaussian lower bound remains sharp in our model whenever $\mu_{i^\star}<1$.

\paragraph{Best-of-both-worlds algorithms and black-box reductions.}
Tsallis-INF combines logarithmic stochastic regret with a worst-case adversarial guarantee \citep{zimmert2021}. Related work on linear bandits studies how the regret depends on the instance and the corruption budget \citep{lee2021,zhao2026}. \citet{dann2023} give a black-box reduction that transforms a class of adversarial algorithms into best-of-both-worlds algorithms. \textsc{PES} takes a logarithmic regret bound under corruption as its starting point and recovers the exact Gaussian coefficient of $\log T$. For example, the sign-loss variant of Tsallis-INF satisfies the stopping-time bound in Assumption~\ref{ass:aux} using only reward signs (Appendix~\ref{app:tsallis-gaussian}). \textsc{PES} samples a reference arm from the pulls of Tsallis-INF and uses the full Gaussian rewards in the pairwise sampling phase.

\subsection{Notation}\label{sec:notation}

Write $[n]=\{1,\ldots,n\}$, $\lVert x\rVert_\infty=\max_{i\in[n]}|x_i|$ for $x\in\mathbb R^n$, and $\mathbf 1\{A\}$ for the indicator of $A$. Let $\mathcal N(\eta,\sigma^2)$ denote the Gaussian distribution with mean $\eta$ and variance $\sigma^2$, and let $\Phi$ and $\phi$ denote the standard normal distribution function and density. We write $x\vee y$ for the maximum of $x$ and $y$ and $x\wedge y$ for their minimum. All logarithms are natural.

\begin{table}[H]
\floatconts{tab:regret-comparison}{\caption{Regret and asymptotic optimality by corruption model.}}{%
\begin{minipage}{\linewidth}
\footnotesize
\setlength{\tabcolsep}{0pt}
\newcommand{\cmpcell}[2]{\parbox[c]{#1\linewidth}{\centering\strut #2\strut}}
\newcommand{\cmprow}[5]{\cmpcell{.225}{#1}&\cmpcell{.145}{#2}&\cmpcell{.18}{#3}&\cmpcell{.32}{#4}&\cmpcell{.13}{#5}\\}
\begin{tabular}{ccccc}
\toprule
\cmprow{Algorithm}{Setting}{Corruption}{Regret bound}{Asymptotic\\optimality}
\midrule
\cmprow{BARBAR\\\citep{gupta2019}}{Bounded}{Adaptive\textsuperscript{$\dagger$}}{$O\!\left(\sum_{i\ne i^\star}\frac{\log^2(KT)}{\Delta_i}+K\mathbb E C\right)$}{$\times$}
\cmprow{Robust TS\\\citep{xu2026}}{Bounded}{Adaptive\textsuperscript{$\ddagger$\S$\parallel$}}{$O(\sqrt{KT\log K}+KC+K)$}{$\times$}
\cmprow{Randomized design\\\citep{lee2021}}{Linear}{Adaptive}{$O(\log^2 T+C)$\textsuperscript{\P}}{$\times$}
\cmprow{IA-FTRL\\\citep{zhao2026}}{Linear}{Adaptive\textsuperscript{\S}}{$O(\log T+\sqrt C)$\textsuperscript{$\ast$}}{$\times$}
\cmprow{Tsallis-INF\\{\scriptsize\citep{zimmert2021}}}{Bounded}{Adaptive\textsuperscript{$\dagger$\S}}{{\scriptsize $O\!\left(\sum_{i\ne i^\star}\frac{\log T}{\Delta_i}+\sqrt{C\!\sum_{i\ne i^\star}\frac{\log T}{\Delta_i}}\right)$}\textsuperscript{$\ast$}}{$\times$}
\midrule
\cmprow{Tsallis-INF (sign loss)}{Gaussian}{Adaptive}{$O\!\left(\sum_{i\ne i^\star}\frac{\log T}{\Delta_i}+\mathbb E C_T\right)$}{$\times$}
\rowcolor[rgb]{0.81,0.91,0.99}
\cmprow{\textsc{PES} (Thm.~\ref{thm:explicit})}{Gaussian}{Adaptive}{$\sum_{i\ne i^\star}\frac{2\log T}{\Delta_i}$\\$+O(\mathbb E C_T+\log\log T)$}{$\checkmark$}
\bottomrule
\end{tabular}
\par\smallskip
Bounds are for fixed instances. $C$ follows each model's convention. \textsc{PES} is asymptotically optimal when $\mu_{i^\star}<1$ and $\mathbb E C_T=o(\log T)$ (Corollary~\ref{cor:asymptotic}).
\par\smallskip
\noindent\textsuperscript{$\dagger$}~The adversary sees the current reward/loss vector.\enspace \textsuperscript{$\ddagger$}~The adversary sees the chosen action and its reward/loss.\enspace \textsuperscript{\S}~Deterministic budget.\enspace \textsuperscript{$\parallel$}~Known budget.\enspace \textsuperscript{\P}~High probability.\enspace \textsuperscript{$\ast$}~Pseudo-regret of corrupted losses.
\end{minipage}%
}
\end{table}

\section{Preliminaries}\label{sec:setting}

We consider a multi-arm bandit problem with $K\ge2$ arms indexed by $[K]$. Each arm $i$ has a Gaussian reward distribution $\mathcal N(\mu_i,1)$ with unknown mean $\mu_i\in[-1,1]$. The learner knows the mean range and variance. Let $i^\star=\arg\max_{i\in[K]}\mu_i$ denote the unique best arm. We write $\Delta_i=\mu_{i^\star}-\mu_i$ for the gap of arm $i$ and $\Delta_{\min}=\min_{i\ne i^\star}\Delta_i$ for the smallest positive gap.

The learner repeatedly pulls an arm and observes only its possibly corrupted reward. On each round $t=1,\ldots,T$, the interaction proceeds as follows.
\begin{enumerate}
  \setlength{\itemsep}{2pt}\setlength{\parsep}{0pt}
  \item[(i)] An adaptive adversary chooses a corruption vector $\epsilon_t\in[-1,1]^K$ using the past and the learner's current action distribution, before observing the learner's fresh randomization or the current reward noise.
  \item[(ii)] The learner chooses $I_t\in[K]$, possibly at random, without observing $\epsilon_t$.
  \item[(iii)] The learner observes $X_t$. Conditional on the past, $\epsilon_t$, and $I_t$,
  \begin{equation}\label{eq:1}
    X_t\sim\mathcal N\!\left(\mu_{I_t}+\epsilon_{t,I_t},1\right).
  \end{equation}
\end{enumerate}
Corruption shifts the Gaussian mean of arm $i$ from $\mu_i$ to $\mu_i+\epsilon_{t,i}$ without changing the variance. The corruption process $(\epsilon_t)_{t\ge1}$ is predictable. We call the environment clean if $\epsilon_t=0$ for all $t$.

\paragraph{Regret and corruption budget.}
We measure the learner's performance by its expected pseudo-regret with respect to the uncorrupted means, which we refer to as regret. Over $T$ rounds, the regret and the corruption budget are
\begin{equation}\label{eq:2}
  R_T=\mathbb E\sum_{t=1}^T\bigl(\mu_{i^\star}-\mu_{I_t}\bigr),\qquad
  C_T=\sum_{t=1}^T\lVert\epsilon_t\rVert_\infty.
\end{equation}
The learner does not know $C_T$. The corruption magnitude $\lVert\epsilon_t\rVert_\infty$ can be attained on an unselected arm. Expectations include the randomness of the learner, the adversary, and the Gaussian rewards.

\section{Pairwise Evidence Sampling}\label{sec:pair-lc}

Pairwise Evidence Sampling (\textsc{PES}) separates the choice of a reference arm from the decisions of when to explore and which alternative arm to sample. A corruption-robust base algorithm controls the cost of choosing a suboptimal reference arm. The evidence accumulated from pairwise comparisons of Gaussian rewards guides exploration and determines the leading constant of logarithmic regret.

As shown in Algorithm~\ref{alg:pair-lc}, \textsc{PES} takes a base algorithm $\mathcal A$ as input and proceeds in epochs of random length. We use the superscript $(m)$ to index epochs. In the \emph{base phase} of epoch~$m$, \textsc{PES} runs $\mathcal A$ for $m$ rounds without restarting it. It samples one of these $m$ pulls uniformly at random and takes the corresponding arm as the \emph{reference arm} $\widetilde I^{(m)}$. In the \emph{pairwise sampling phase}, \textsc{PES} suspends $\mathcal A$ and calls \textsc{PairwiseSample} (Algorithm~\ref{alg:challenger}). This procedure plays the reference arm for a random number of rounds and then pulls a distinct \emph{alternative arm} $J^{(m)}$ once. We call this final pull the \emph{exploration pull}.

\begin{algorithm}[!htbp]
\floatconts{alg:pair-lc}{\caption{\textsc{PES}$(\mathcal A)$}}{%
\small
\begin{algorithmic}[1]
  \Require Base algorithm $\mathcal A$.
  \State Initialize $\mathcal A$ and the persistent state of \textsc{PairwiseSample} once.
  \For{epochs $m=1,2,\ldots$}
    \For{$k=1,\ldots,m$}
      \State Play $I_{k}^{(m)}$ chosen by $\mathcal A$ and return $(I_{k}^{(m)},X)$ to $\mathcal A$.
    \EndFor
    \State Draw  $\widetilde I^{(m)}\sim\operatorname{Unif}(I_{1}^{(m)},\ldots,I_{m}^{(m)})$.
    \State Run \textsc{PairwiseSample}$(\widetilde I^{(m)})$.
  \EndFor
\end{algorithmic}%
}
\end{algorithm}

\paragraph{Choosing the reference arm.}
In the base phase of epoch~$m$, \textsc{PES} runs the base algorithm $\mathcal A$ for $m$ rounds. Let $I_{k}^{(m)}$ denote the arm played on the $k$th round of this phase. At the end of the phase, \textsc{PES} samples one of the $m$ pulls uniformly at random and selects the corresponding arm as the reference arm $\widetilde I^{(m)}$. Equivalently,
\begin{equation}\label{eq:10}
  \Pr(\widetilde I^{(m)}=i\mid I_{1}^{(m)},\ldots,I_{m}^{(m)})
  =\frac{1}{m}\sum_{k=1}^m \mathbf 1\{I_{k}^{(m)}=i\}.
\end{equation}
The regret guarantee of $\mathcal A$ controls the cumulative gap of its pulls but provides little information about the gap of any particular pull, such as the last one in the base phase. Uniform sampling ensures that the conditional expected gap of the reference arm equals the average gap of the base pulls. We can therefore use the regret guarantee of $\mathcal A$ to control the expected gap of the reference arm.

\paragraph{When to explore and which arm to sample.}
In the pairwise sampling phase of epoch~$m$, \textsc{PairwiseSample} (Algorithm~\ref{alg:challenger}) plays the reference arm $\widetilde I^{(m)}$ for a random number $N^{(m)}\ge 1$ of rounds, followed by a single pull of an alternative arm $J^{(m)}\ne\widetilde I^{(m)}$. We denote the set of rounds in this phase by $\mathcal P^{(m)}=\{a^{(m)},\ldots,t^{(m)}\}$.

Throughout the algorithm, we maintain a matrix of pairwise evidence scores. For each ordered pair $i\ne j$, the score $\mathcal E_{i,j}^{(m)}$ measures the evidence accumulated through epoch~$m$ that arm $i$ is worse than arm $j$. These scores guide two decisions in each pairwise sampling phase, namely how long to play the reference arm and which alternative arm to sample.

At the start of the pairwise sampling phase, we compute
\begin{equation}\label{eq:11}
 H^{(m)}=\left(\sum_{j\ne\widetilde I^{(m)}}\frac{1}{\mathcal E_{j,\widetilde I^{(m)}}^{(m-1)}}\right)^{-1},
 \qquad
 p_{i}^{(m)}=\begin{cases}
  0, & i=\widetilde I^{(m)},\\[2pt]
  H^{(m)}/\mathcal E_{i,\widetilde I^{(m)}}^{(m-1)}, & i\ne\widetilde I^{(m)}.
 \end{cases}
\end{equation}
Both $H^{(m)}$ and $p^{(m)}$ remain fixed throughout the phase. Stronger evidence against all alternatives leads to longer runs of reference pulls. Among the alternatives, arms with less evidence against them are more likely to be sampled.

After $n\ge 1$ consecutive reference pulls, we decide whether to use the next round for the exploration pull. Once the adversary has committed to the corruption vector for that round, we use fresh randomness to draw a Bernoulli random variable with success probability
\begin{equation}\label{eq:12}
 h_{n}^{(m)}=\frac{4n}{(H^{(m)}+4)(H^{(m)}+2n+2)}.
\end{equation}
On success, we independently draw $J^{(m)}\sim p^{(m)}$ and play it once, ending the pairwise sampling phase. Otherwise, we play the reference arm again. Conditional on the history at the start of the phase, the expected number of reference pulls is $H^{(m)}+3$ (Appendix~\ref{app:a1}).

\Needspace{7\baselineskip}
\paragraph{Updating pairwise evidence.} For each ordered pair $i\ne j$ and each $\gamma\in(0,2)$, we maintain a weight $W_{i,j}(\gamma)$ initialized to $W_{i,j}^{(0)}(\gamma)=1$. We define the mixture evidence by
\begin{equation}
 \mathcal E_{i,j}^{(m)}=\int_0^2 \frac{\gamma}{2}W_{i,j}^{(m)}(\gamma)\,d\gamma.
\end{equation}
Let $\bar X_{\mathrm R}^{(m)}$ denote the average reward of the $N^{(m)}$ reference pulls and $X_{\mathrm A}^{(m)}$ the reward of the alternative arm. We update only the weights associated with the ordered pair $(J^{(m)},\widetilde I^{(m)})$ according to
\begin{equation}\label{eq:challenge-update}
\begin{aligned}
 W_{J^{(m)},\widetilde I^{(m)}}^{(m)}(\gamma)
 & = W_{J^{(m)},\widetilde I^{(m)}}^{(m-1)}(\gamma)\\
 &\quad{}\times\exp\!\left\{\gamma\left(\min\!\left\{\bar X_{\mathrm R}^{(m)},1+\frac{1}{4\gamma}\right\}-X_{\mathrm A}^{(m)}\right)
 -\frac{\gamma^2}{2}\left(1+\frac{1}{N^{(m)}}\right)\right\}.
\end{aligned}
\end{equation}
Our update draws on mixture martingales, which have been used to analyze stopping rules for sequential identification in bandits \citep{kaufmann2021mixture} and to construct time-uniform confidence sequences \citep{howard2021time}. To see the connection, consider a clean comparison with reference arm $j$ and alternative arm $i$, and temporarily omit clipping. The reward difference $D^{(m)}=\bar X_{\mathrm R}^{(m)}-X_{\mathrm A}^{(m)}$ serves as a test statistic for whether $\mu_j>\mu_i$. Conditional on the history at the start of the phase, $N^{(m)}$, and $J^{(m)}=i$, we have $D^{(m)}\sim\mathcal N(\mu_j-\mu_i,1+1/N^{(m)})$.

Let $f_\eta$ denote the density of $\mathcal N(\eta,1+1/N^{(m)})$. For each $\gamma\in(0,2)$, the unclipped multiplier in \eqref{eq:challenge-update} is the likelihood ratio of an exponentially tilted Gaussian to the equal-means model,
\[
 \frac{f_{\gamma(1+1/N^{(m)})}(D^{(m)})}{f_0(D^{(m)})}
 =\exp\!\left\{\gamma D^{(m)}-\frac{\gamma^2}{2}\left(1+\frac{1}{N^{(m)}}\right)\right\}.
\]
Thus, in the clean setting without clipping, $W_{i,j}(\gamma)$ is the cumulative likelihood ratio over all epochs in which $j$ is the reference arm and $i$ is the alternative arm.

We use this evidence to regulate exploration. When the reference arm is optimal, mixing over $\gamma$ lets us recover the Gaussian information rate $\Delta_i^2/2$ per exploration pull to leading order without knowing $\Delta_i$ (Section~\ref{sec:proof}). As evidence against arm $i$ grows, we explore it less frequently. Clipping the reference arm's average reward limits how much corruption can inflate this evidence.

\begin{algorithm}[H]
\floatconts{alg:challenger}{\caption{\textsc{PairwiseSample}$(\widetilde I^{(m)})$}}{%
\small
\begin{algorithmic}[1]
  \Require Reference arm $\widetilde I^{(m)}$.
  \Statex \textbf{Persistent state:} $W_{i,j}(\gamma)$, initially $1$ for $i\ne j$ and $0<\gamma<2$.
  \State Compute $H^{(m)}$ and $p^{(m)}$ by \eqref{eq:11}, with $p_{\widetilde I^{(m)}}^{(m)}=0$, and fix them for this call.
  \State Play $\widetilde I^{(m)}$, observe $X$, and set $n\gets1$, $Y\gets X$.
  \Repeat
    \State Once the corruption vector is fixed, draw $\mathsf{stop}\sim\mathrm{Bernoulli}(h_{n}^{(m)})$ with a fresh coin by \eqref{eq:12}.
    \If{$\mathsf{stop}=0$}
      \State Play $\widetilde I^{(m)}$, observe $X$, and set $Y\gets Y+X$, $n\gets n+1$.
    \Else
      \State Draw $J^{(m)}\sim p^{(m)}$ independently, play $J^{(m)}$, and observe $X_{\mathrm A}^{(m)}$.
    \EndIf
  \Until{$\mathsf{stop}=1$}
  \State Set $N^{(m)}\gets n$ and $\bar X_{\mathrm R}^{(m)}\gets Y/N^{(m)}$.
  \State Update only $W_{J^{(m)},\widetilde I^{(m)}}$ by \eqref{eq:challenge-update} for all $\gamma\in(0,2)$ and return.
\end{algorithmic}%
}
\end{algorithm}

\section{Main Results}\label{sec:results}

In this section, we establish the regret guarantees of \textsc{PES} and outline the proof of our main theorem.

\subsection{Regret bounds and asymptotic optimality}\label{sec:lower}

We first specify the requirement on the base algorithm $\mathcal A$. Since the pairwise sampling phases have random lengths, the number of times \textsc{PES} invokes $\mathcal A$ by a fixed horizon $T$ is itself random. We therefore require a regret guarantee that holds at stopping times.

Let $\tau_s$ denote the time of the $s$th base round, and let $\mathcal H_{s-1}$ denote the full history immediately before $\mathcal A$ chooses $I_{\tau_s}$, including any intervening pairwise sampling phases.

\begin{auxassumption}[Stopping-time regret guarantee]\label{ass:aux}
The anytime base algorithm $\mathcal A$ uses only the bandit feedback from base rounds and requires no knowledge of the horizon, means, gaps, or corruption budget. There exist constants $\alpha,\beta\ge0$, independent of the instance, such that for every admissible instance and adaptive adversary, and every bounded integer-valued $S\ge1$ with $\{S\ge s\}\in\mathcal H_{s-1}$ for each $s$,
\[
 \mathbb E\sum_{s=1}^S\Delta_{I_{\tau_s}}
 \le \alpha\sum_{i\ne i^\star}\frac{\mathbb E\log(eS)}{\Delta_i}+\beta\,\mathbb E\sum_{s=1}^S\lVert\epsilon_{\tau_s}\rVert_\infty.
\]
\end{auxassumption}

We apply Assumption~\ref{ass:aux} with $S$ equal to the number of base rounds by time $T$. Indeed, the event $\{S\ge s\}=\{\tau_s\le T\}$ is measurable with respect to $\mathcal H_{s-1}$.

Assumption~\ref{ass:aux} does not require the base algorithm to be asymptotically optimal. As a concrete instantiation, we adapt Tsallis-INF \citep{zimmert2021} to Gaussian rewards by retaining only the sign of each observation. We show in Appendix~\ref{app:tsallis-gaussian} that this variant satisfies Assumption~\ref{ass:aux} with $\alpha=72\pi e<620$ and $\beta=4\sqrt e<6.6$.

We are now ready to state our main result.

\begin{theorem}[Finite-time regret bound]\label{thm:explicit}
Let $\mathcal A$ satisfy Assumption~\ref{ass:aux}. For every $K\ge2$, every $\mu\in[-1,1]^K$ with a unique best arm, every adaptive adversary, every integer $T\ge1$ and every $\rho>0$, \textup{\textsc{PES}}$(\mathcal A)$ satisfies
\begin{equation}\label{eq:3}
\begin{aligned}
 R_T\le {}& \sum_{i\ne i^\star}\frac{2\log T}{\Delta_i}
 +\big[27\vee(\beta+\rho)\big]\,\mathbb E C_T\\
 &+O\!\left(\sum_{i\ne i^\star}\frac{1+\alpha}{\Delta_i}
 \log\!\left(\frac{eK(1+\alpha)\log(eT)}{\Delta_i}\right)
 +\frac{1+\beta}{\Delta_{\min}(\rho\wedge 1)}\right).
\end{aligned}
\end{equation}
The implicit constant is absolute. The algorithm requires no knowledge of $\alpha$, $\beta$, or $\rho$.
\end{theorem}

Theorem~\ref{thm:explicit} shows that the coefficient of $\log T$ in the regret bound for \textsc{PES} is independent of the leading constant in the base algorithm's regret guarantee. In particular, $\alpha$ appears only in the lower-order term, while the dependence on expected corruption remains linear. Consequently, when $\mathbb E C_T=o(\log T)$ and $\mu_{i^\star}<1$, \textsc{PES} attains the same Lai--Robbins constant as asymptotically optimal algorithms in the clean setting.

\begin{corollary}[Asymptotic optimality]\label{cor:asymptotic}
Let $\mathcal A$ satisfy Assumption~\ref{ass:aux}. Fix an instance with a unique best arm $i^\star$ and $\mu_{i^\star}<1$. For every adaptive adversary with $\mathbb E C_T=o(\log T)$, \textup{\textsc{PES}}$(\mathcal A)$ satisfies
\begin{equation}\label{eq:4}
 \lim_{T\to\infty}\frac{R_T}{\log T}=\sum_{i\ne i^\star}\frac{2}{\Delta_i}.
\end{equation}
\end{corollary}

\begin{proof}
For fixed $\rho>0$, both the corruption term and the remainder in \eqref{eq:3} are $o(\log T)$. Dividing by $\log T$ gives the upper bound in \eqref{eq:4}. The matching lower bound follows from Lemma~\ref{lem:leading}, since \eqref{eq:3} guarantees logarithmic regret on every fixed clean instance with a unique optimum.
\end{proof}

The following lemma establishes a matching lower bound directly under adaptive corruption. Even with sublogarithmic expected corruption, any algorithm with logarithmic regret on every fixed clean instance must pull each suboptimal arm at least as often, to leading order in expectation, as the classical Lai--Robbins lower bound prescribes.

\begin{lemma}[Gaussian lower bound under adaptive corruption]\label{lem:leading}
Consider an algorithm with $O_\nu(\log T)$ regret on every fixed clean instance $\nu\in[-1,1]^K$ with a unique best arm. The algorithm may know $T$ but observes neither the corruption vectors nor the corruption budget.
Fix an instance $\mu$ with a unique best arm $i^\star$ and $\mu_{i^\star}<1$. For every adaptive adversary with $\mathbb E C_T=o(\log T)$ and each $i\ne i^\star$, the pull count $N_i(T)=\sum_{t=1}^T\mathbf 1\{I_t=i\}$ satisfies
\[
  \liminf_{T\to\infty}\frac{\mathbb E N_i(T)}{\log T}\ge\frac{2}{\Delta_i^2}.
\]
Consequently,
\[
  \liminf_{T\to\infty}\frac{R_T}{\log T}
  \ge \sum_{i\ne i^\star}\frac{2}{\Delta_i}.
\]
\end{lemma}

The proof in Appendix~\ref{app:c1} uses a change of measure. Under the assumption $\mathbb E C_T=o(\log T)$, adaptive corruption contributes only $o(\log T)$ to the information bound.

Finally, the condition $\mathbb E C_T=o(\log T)$ in Corollary~\ref{cor:asymptotic} is sharp. As shown in Appendix~\ref{app:log-corruption}, for any $c>0$, a randomized oblivious adversary with $\mathbb E C_T=c\log T+O(1)$ can force the leading regret coefficient above the Lai--Robbins constant.

\subsection{Proof Outline of Theorem~\ref{thm:explicit}}\label{sec:proof}

In this subsection, we provide the proof outline of Theorem~\ref{thm:explicit}.
Its detailed proof is deferred to Appendix~\ref{app:a}.

To facilitate the analysis,
we introduce the following notations.
Fix $T\ge1$. Let $\mathcal S$ denote the set of base rounds through $T$ and $\mathcal P=[T]\setminus\mathcal S$ the set of pairwise sampling rounds. Write $m(t)$ for the epoch containing round $t$. We partition the pairwise sampling rounds according to whether the reference arm is optimal and count the distinct epochs in each part.
\[
\begin{aligned}
 \mathcal P^\star&=\{t\in\mathcal P:\widetilde I^{(m(t))}=i^\star\},
 & \mathcal P^-&=\{t\in\mathcal P:\widetilde I^{(m(t))}\ne i^\star\},\\
 M^\star&=\bigl|\{m(t):t\in\mathcal P^\star\}\bigr|,
 & M^-&=\bigl|\{m(t):t\in\mathcal P^-\}\bigr|.
\end{aligned}
\]

\paragraph{Part I: Regret decomposition.}
For any finite, possibly random set of rounds $\mathcal I\subseteq\mathbb N$, write
\[
  C_{\mathcal I}=\sum_{t\in\mathcal I}\lVert\epsilon_t\rVert_\infty,\qquad
  R_{\mathcal I}=\mathbb E\sum_{t\in\mathcal I}\Delta_{I_t}
\]
for the corruption budget and regret on $\mathcal I$, respectively.
The partition above gives
\[
 R_T=R_{\mathcal S}+R_{\mathcal P^\star}+R_{\mathcal P^-}.
\]
At the stopping time $S=|\mathcal S|$, Assumption~\ref{ass:aux} bounds the base regret $R_{\mathcal S}$ (Appendix~\ref{app:a2}). Parts~II and~III bound $R_{\mathcal P^\star}$ and $R_{\mathcal P^-}$, respectively.

\paragraph{Part II: Exploration with an optimal reference arm.}
We first bound the regret incurred during pairwise sampling phases in which the reference arm is optimal. In these phases, only exploration pulls incur regret. The following lemma gives the leading term in Theorem~\ref{thm:explicit} without requiring a regret guarantee from the base algorithm.

\begin{lemma}[Optimal reference arm]\label{lem:4}
Consider \textup{\textsc{PES}} with an arbitrary base algorithm $\mathcal A$. For every Gaussian bandit instance with $\mu\in[-1,1]^K$ and a unique best arm $i^\star$, every adaptive adversary, and every deterministic horizon $T\ge1$,
\begin{equation}\label{eq:17}
\begin{aligned}
 R_{\mathcal P^\star}
 &\le \sum_{i\ne i^\star}\frac{2\log T}{\Delta_i}
       +3\mathbb E C_{\mathcal P^\star}\\
 &\quad +O\!\left(\sum_{i\ne i^\star}
 \frac{\log\log(eT)+\log(2e/\Delta_i)+\mathbb E\log(1\vee M^\star)}{\Delta_i}\right).
\end{aligned}
\end{equation}
The implicit constant is absolute.
\end{lemma}

Let $\bar{\mathcal E}_{i,i^\star}$ be the evidence against arm $i$ after completing any unfinished pairwise sampling phase without further corruption. Summing the evidence bounds in Appendix~\ref{app:a3} over arms gives
\[
\begin{aligned}
 R_{\mathcal P^\star}
 -\underbrace{3\mathbb E C_{\mathcal P^\star}}_{\text{Cost of corruption}}
 &\le \sum_{i\ne i^\star}\frac{2}{\Delta_i}\,
 \underbrace{\mathbb E\log\bar{\mathcal E}_{i,i^\star}}_{\le\,\log T+O(1)}\\
 &\quad+O\!\left(\sum_{i\ne i^\star}
 \frac{\log\log(eT)+\log(2e/\Delta_i)+\mathbb E\log(1\vee M^\star)}{\Delta_i}\right).
\end{aligned}
\]
To see why regret is controlled by evidence, recall that a tilt near $\Delta_i$ yields about $\Delta_i^2/2$ in log evidence per clean exploration pull of arm $i$. Multiplying by $2/\Delta_i$ converts this gain into the regret $\Delta_i$ and cancels the factor $\Delta_i$ in the corruption penalty. After rescaling, each phase contributes at most six times its effective corruption to the penalty. Randomized stopping gives each round's corruption an expected weight of at most $1/2$ (Appendix~\ref{app:a1}), yielding the coefficient $3$ after summation.

The exploration rule bounds the expected log evidence by $\log T+O(1)$ because \textsc{PES} explores arm $i$ less often as evidence against it grows.

\paragraph{Part III: Cost of a suboptimal reference arm.}
We next bound the regret incurred during pairwise sampling phases with a suboptimal reference arm.

\begin{lemma}[Suboptimal reference arm]\label{lem:5}
Consider \textup{\textsc{PES}} with an arbitrary base algorithm $\mathcal A$. For every Gaussian bandit instance with $\mu\in[-1,1]^K$ and a unique best arm $i^\star$, every adaptive adversary, and every deterministic horizon $T\ge1$,
\begin{equation}\label{eq:18}
 R_{\mathcal P^-}\le \frac{e^4-1}{2}\,\mathbb E C_{\mathcal P^-}+O(K+\mathbb E M^-).
\end{equation}
The implicit constant is absolute.
\end{lemma}

Fix a pairwise sampling phase with reference arm $j\ne i^\star$, and let $\mathbb E^{(m)}$ denote expectation conditional on its starting history. As in Part~II, we complete the phase without further corruption if it extends beyond $T$.
The stopping rule gives $\mathbb E^{(m)}N^{(m)}=H^{(m)}+3$ (Appendix~\ref{app:a1}). Since the exploration pull costs at most two,
\[
 \mathbb E^{(m)}\!\left[\sum_{t\in\mathcal P^{(m)}}\Delta_{I_t}\right]
 =\Delta_j H^{(m)}+O(1).
\]

To control $\Delta_j H^{(m)}$, fix $j$ and define the potential
\[
 \mathcal V_j^{(m)}
 :=\int_0^2 a(\gamma) W_{i^\star,j}^{(m)}(\gamma)\,\frac{\gamma}{2}\,d\gamma,
 \qquad a(\gamma)=\frac{\Delta_j}{1-e^{-\gamma\Delta_j}}.
\]
The factor $a(\gamma)$ compensates for slower decay at smaller tilts and is used only in the analysis. In a clean phase, conditional on $J^{(m)}=i^\star$, the expected multiplier in \eqref{eq:challenge-update} is at most $e^{-\gamma\Delta_j}$ (Appendix~\ref{app:a4}). Hence
\[
\begin{aligned}
 &\mathbb E^{(m)}\!\left[\mathcal V_j^{(m-1)}-\mathcal V_j^{(m)}
     \mid J^{(m)}=i^\star\right]\\
 &\quad\ge \int_0^2 \underbrace{a(\gamma)(1-e^{-\gamma\Delta_j})}_{=\Delta_j}
 W_{i^\star,j}^{(m-1)}(\gamma)\,\frac{\gamma}{2}\,d\gamma
 =\Delta_j \mathcal E_{i^\star,j}^{(m-1)}.
\end{aligned}
\]
Every other choice of $J^{(m)}$ leaves the potential unchanged. Averaging over the alternative arm therefore gives an expected decrease of at least $\Delta_j p_{i^\star}^{(m)}\mathcal E_{i^\star,j}^{(m-1)}=\Delta_j H^{(m)}$ by \eqref{eq:11}. Under adaptive corruption, Appendix~\ref{app:a4} gives
\begin{equation}\label{eq:clean-drift}
 \Delta_j H^{(m)}
 \le \mathbb E^{(m)}\!\left[\mathcal V_j^{(m-1)}-\mathcal V_j^{(m)}\right]
 +\frac{e^4-1}{2}\,\mathbb E^{(m)} C_{\mathcal P^{(m)}}+O(1).
\end{equation}
The additive $O(1)$ term accounts for the dependence of later corruption on earlier reward noise. Lemma~\ref{lem:tilt-shifts} bounds the resulting error in the normalized multiplier by $O(1/N^{(m)})$, and randomized stopping ensures $H^{(m)}\mathbb E^{(m)}[1/N^{(m)}]\le2$ (Appendix~\ref{app:a1}).

For each $j$, the potential differences telescope across phases with reference arm $j$. Since $\mathcal V_j^{(0)}=O(1)$ and $\mathcal V_j^{(m)}\ge0$, the total contribution of the potentials is $O(K)$. Summing over phases yields \eqref{eq:18}.

\paragraph{Part IV: Combining the bounds.}
Let $M$ be the number of epochs started by time $T$. Only two quantities remain to be bounded. Lemma~\ref{lem:5} depends on $\mathbb E M^-$. Since $S\le M^2$ and $1\vee M^\star\le M$, $\mathbb E\log M$ controls the logarithmic terms in both Assumption~\ref{ass:aux} and Lemma~\ref{lem:4}.

Substituting these bounds into the regret decomposition in Part~I gives
\[
\begin{aligned}
 R_T
 &\le \sum_{i\ne i^\star}\frac{2\log T}{\Delta_i}
 +\beta\,\mathbb E C_{\mathcal S}
 +3\,\mathbb E C_{\mathcal P^\star}
 +\frac{e^4-1}{2}\,\mathbb E C_{\mathcal P^-}\\
 &\quad+O\!\Biggl(
 \sum_{i\ne i^\star}\frac{\log(2e\log(eT)/\Delta_i)+\alpha}{\Delta_i}
 +\underbrace{\mathbb E M^-+(1+\alpha)\,\mathbb E\log M
 \sum_{i\ne i^\star}\frac{1}{\Delta_i}}_{\text{remaining terms}}
 \Biggr).
\end{aligned}
\]
Each suboptimal base pull in epoch $m$ incurs a gap of at least $\Delta_{\min}$ but has probability only $1/m$ of being selected as the reference pull. Therefore, separating the first $m_0$ epochs gives, for any integer $m_0\ge0$ (Appendix~\ref{app:a5}),
\[
 \mathbb E M^-\le m_0+\frac{R_{\mathcal S}}{(m_0+1)\Delta_{\min}}.
\]
Thus a fixed $m_0$ can make the coefficient of $R_{\mathcal S}$ arbitrarily small.

Each of the first $M-1$ epochs contains a suboptimal pull. A suboptimal reference arm was pulled in the base phase, whereas an optimal reference arm forces a suboptimal exploration pull. Hence $\Delta_{\min}\mathbb E[M-1]\le R_{\mathcal S}+R_{\mathcal P^\star}$, and Jensen's inequality gives
\begin{equation}\label{eq:14}
 \mathbb E\log M
 \le \log\!\left(1+\frac{R_{\mathcal S}+R_{\mathcal P^\star}}{\Delta_{\min}}\right)
 \le \log\!\left(1+\frac{R_T}{\Delta_{\min}}\right).
\end{equation}
On a fixed clean instance, $M\le T$ first gives $R_T=O(\log(eT))$. By \eqref{eq:14}, $\mathbb E\log M=O(\log\log(eT))$, so only Lemma~\ref{lem:4} contributes to the leading $\log T$ term.

Under corruption, the first bound in \eqref{eq:14} excludes $R_{\mathcal P^-}$, preserving the coefficient $(e^4-1)/2$ on $\mathbb E C_{\mathcal P^-}$. Appendix~\ref{app:a6} chooses $m_0$ and bounds the logarithm to keep the coefficient on $\mathbb E[C_{\mathcal S}+C_{\mathcal P^\star}]$ at most $4\vee(\beta+\rho)$. Rounding $(e^4-1)/2$ up to $27$ yields \eqref{eq:3}.

\section{Conclusion}\label{sec:conclusion}

With any base algorithm satisfying Assumption~\ref{ass:aux}, \textsc{PES} attains the Lai--Robbins constant on every fixed Gaussian instance with a unique best arm $i^\star$ and $\mu_{i^\star}<1$ whenever $\mathbb E C_T=o(\log T)$. For any adaptive adversary, the regret bound adds at most $O(\mathbb E C_T+\log\log T)$ to the leading logarithmic term.

For \textsc{PES} with sign-loss Tsallis-INF, our regret bound has coefficient $(e^4-1)/2$ on $\mathbb E C_T$ (Appendix~\ref{app:a6}). Without corruption side information, any algorithm with logarithmic clean regret requires a coefficient of at least $2$ in a uniform bound of this form (Proposition~\ref{prop:necessary}). Can one attain the coefficient $2$ while preserving the Lai--Robbins constant?
\clearpage
\section*{AI Statement}\renewcommand{\bibfont}{\small}
The authors provided the initial intuition. Discussions with ChatGPT 6.3 Astra and 6.2 Astra helped develop the main idea, refine the algorithm, and check the proofs. The authors finalized the manuscript with editorial assistance from ChatGPT 6.3.

\bibliography{references}
\clearpage
\appendix
\input{proofs}
\input{tsallis-gaussian}
\end{document}

%% file: proofs.tex
\section{Proof of the Regret Upper Bound}\label{app:a}

We follow the decomposition in Section~\ref{sec:proof}. When the reference arm is optimal, the log evidence against each alternative controls how often we explore it. When the reference arm is suboptimal, the decrease in the potential from Part~III controls how long we play it. After proving Lemmas~\ref{lem:4} and~\ref{lem:5}, we use the regret on base rounds to bound the number of epochs and complete the proof of Theorem~\ref{thm:explicit}.

Fix $T\ge1$. We analyze every pairwise sampling phase that starts by $T$, completing the last such phase with $\epsilon_t=0$ for $t>T$ if necessary. The event $\{a^{(m)}\le T\}$ is known at phase start, whereas requiring $t^{(m)}\le T$ would condition on the stopping decisions we wish to average over. Completion adds at most one exploration pull, leaves $M^\star$, $M^-$ and all corruption budgets unchanged, and can only increase the cumulative gap. We write $\mathbb P^{(m)}$ and $\mathbb E^{(m)}$ for probability and expectation conditional on the history at phase start, including $\widetilde I^{(m)}$.

\subsection{Auxiliary lemmas}\label{app:a1}

A unit of corruption on a reference pull enters the comparison with weight $1/N^{(m)}$, while a unit on the exploration pull enters with weight one. The stopping rule makes the expected weight the same on every round, even when the adversary uses earlier observations to decide when to corrupt.

\begin{lemma}[Randomized stopping and effective corruption]\label{lem:3}
The number of reference pulls satisfies
\begin{equation}\label{eq:15}
 \mathbb E^{(m)} N^{(m)}=H^{(m)}+3,\qquad
 \mathbb E^{(m)}[1/N^{(m)}]=\frac{2}{H^{(m)}+4}.
\end{equation}
The effective corruption
\[
 \widetilde C^{(m)}
 :=\frac{C_{\mathcal P^{(m)}\setminus\{t^{(m)}\}}}{N^{(m)}}
   +\lVert\epsilon_{t^{(m)}}\rVert_\infty
 \in[0,2]
\]
satisfies
\begin{equation}\label{eq:21}
 \mathbb E^{(m)}\widetilde C^{(m)}
 =\frac{2}{H^{(m)}+4}\,\mathbb E^{(m)} C_{\mathcal P^{(m)}}.
\end{equation}
\end{lemma}

\begin{proof}
Within this proof we suppress the epoch index on $N$, $H$ and $h_n$. Conditional on the starting history, $H$ is fixed and $N$ depends only on fresh stopping coins. By \eqref{eq:12},
\[
 1-h_n=\frac{H+2}{H+4}\frac{H+2n+4}{H+2n+2}.
\]
Multiplying the continuation probabilities gives, for $n\ge1$,
\[
 \mathbb P^{(m)}(N\ge n)
 =\left(\frac{H+2}{H+4}\right)^{n-1}\frac{H+2n+2}{H+4},
 \quad
 \mathbb P^{(m)}(N=n)
 =\left(\frac{H+2}{H+4}\right)^{n-1}\frac{4n}{(H+4)^2}.
\]
The sum of the first expression over $n\ge1$ is $H+3$. The second gives
\[
 \mathbb E^{(m)}[1/N\mid N\ge n]
 =\frac{\sum_{k\ge n}\mathbb P^{(m)}(N=k)/k}{\mathbb P^{(m)}(N\ge n)}
 =\frac{2}{H+2n+2}.
\]
Taking $n=1$ proves the second identity in \eqref{eq:15}.

Now condition on the history just after the adversary chooses $\epsilon_t$ on a round of the phase. On the first round, the expected weight of $\lVert\epsilon_t\rVert_\infty$ is $\mathbb E^{(m)}[1/N]$. After $n\ge1$ reference pulls, the next coin decides whether this round has weight one or $1/N$. Since the remaining coins are fresh, the expected weight is
\[
 h_n+(1-h_n)\mathbb E^{(m)}[1/N\mid N\ge n+1]
 =h_n+(1-h_n)\frac{2}{H+2n+4}
 =\frac{2}{H+4}.
\]
In both cases the corruption magnitude and membership of the round in the phase are already known. Multiplying by that magnitude, taking expectations conditional on the starting history and summing the nonnegative terms proves \eqref{eq:21}.
\end{proof}

The second lemma addresses a dependence that arises in Part~III. Later corruption can depend on earlier Gaussian noise, so tilting the noise can change the expected corruption. For $x=\widetilde C^{(m)}/2$ and $n=N^{(m)}$, the bound below limits the resulting additive error to order $1/n$. This order matters because \eqref{eq:15} gives $H^{(m)}\mathbb E^{(m)}[1/N^{(m)}]\le2$.

\begin{lemma}[Gaussian tilt bound]\label{lem:tilt-shifts}
Let $\xi_t$ be $\mathcal F_t$-measurable and conditionally standard normal given $\mathcal F_{t-1}$ for $1\le t\le n$. Let $u_t\in[0,1]$ be $\mathcal F_{t-1}$-measurable for $1\le t\le n+1$. Set
\[
 x=\frac12\left(\frac1n\sum_{t=1}^n u_t+u_{n+1}\right),\qquad
 \Lambda_\gamma=\exp\left(\frac\gamma n\sum_{t=1}^n \xi_t-\frac{\gamma^2}{2n}\right).
\]
For $0<\gamma\le2$,
\[
 \mathbb E\!\left[\Lambda_\gamma\frac{e^{2\gamma x}-1}{e^{2\gamma}-1}\right]
 \le \mathbb E x+\frac{2+12\log 2}{n}.
\]
\end{lemma}
\begin{proof}
Write $dQ=\Lambda_\gamma\,d\mathbb P$. By the product of the Gaussian likelihood ratios, $\widetilde\xi_t=\xi_t-\gamma/n$ is conditionally standard normal given $\mathcal F_{t-1}$ under $Q$. Put $V=\mathbb E_Q[x(1-x)]$. We claim that
\begin{equation}\label{eq:tilt-cov}
 \left|\mathbb E_Q\!\left[x\sum_{t=1}^n\widetilde\xi_t\right]\right|\le\sqrt{8nV\log 2}.
\end{equation}
Given $\mathcal F_n$, draw $A\sim\operatorname{Bernoulli}(x)$ using fresh randomness. Then $\mathbb E_Q[A\mid\mathcal F_n]=x$, so we may replace $x$ by $A$ in the expectation in \eqref{eq:tilt-cov}. For $1\le t\le n$ put
\[
 q_t=Q(A=1\mid\mathcal F_{t-1}),\qquad v_t=q_t(1-q_t),\qquad
 c_t=\mathbb E_Q[A\widetilde\xi_t\mid\mathcal F_{t-1}].
\]
Given the past, the means of $\widetilde\xi_t$ conditional on $A=1$ and $A=0$ are $c_t/q_t$ and $-c_t/(1-q_t)$ whenever defined. The relative entropy of a law of mean $a$ with respect to $\mathcal N(0,1)$ is at least $a^2/2$, by comparison with $\mathcal N(a,1)$. Weighting these two bounds by $q_t$ and $1-q_t$ gives a lower bound on the information about $A$ revealed by $\widetilde\xi_t$. Since $\mathcal F_t$ reveals $\widetilde\xi_t$, the conditional entropies in nats satisfy
\[
 \sum_{t=1}^n\mathbb E_Q\frac{c_t^2}{2v_t}
 \le\sum_{t=1}^n\big[\mathsf H_Q(A\mid\mathcal F_{t-1})-\mathsf H_Q(A\mid\mathcal F_t)\big]
 \le\log 2 ,
\]
where $0/0=0$. The $\mathcal F_{t-1}$-measurability of $u_t$ and $v_t\le q_t(1-u_t)+(1-q_t)u_t$ give
\[
 \sum_{t=1}^n\mathbb E_Q v_t
 \le\mathbb E_Q\!\left[x\sum_{t=1}^n(1-u_t)+(1-x)\sum_{t=1}^n u_t\right]
 \le4nV .
\]
Here $\sum_{t=1}^n u_t\le2nx$ and $\sum_{t=1}^n(1-u_t)\le2n(1-x)$. Cauchy--Schwarz applied to $\sum_t\mathbb E_Q c_t$ now proves \eqref{eq:tilt-cov}.

The power series for the exponential and $x^j\le x^2$ for $j\ge2$ yield
\[
 \frac{e^{2\gamma x}-1}{e^{2\gamma}-1}\le x-\lambda_\gamma x(1-x),
 \qquad \lambda_\gamma=1-\frac{2\gamma}{e^{2\gamma}-1}\ge\frac{\gamma}{1+\gamma}.
\]
Since $d\mathbb P/dQ=\exp(-\gamma\sum_t \widetilde\xi_t/n-\gamma^2/(2n))$, the inequality $e^y\ge1+y$ and \eqref{eq:tilt-cov} give
\begin{align*}
 \mathbb E_Q\frac{e^{2\gamma x}-1}{e^{2\gamma}-1}-\mathbb E x
 &\le\gamma\sqrt{8V\log 2/n}+\frac{\gamma^2}{2n}-\lambda_\gamma V\\
 &\le\frac{\gamma^2}{n}\left(\frac12+\frac{2\log 2}{\lambda_\gamma}\right)
 \le\frac{2+12\log 2}{n}.
\end{align*}
The first inequality on the second line follows by maximizing the quadratic in $\sqrt V$. The last uses $\lambda_\gamma\ge\gamma/(1+\gamma)$ and $\gamma\le2$.
\end{proof}

\subsection{Proof of Lemma~\ref{lem:4}}\label{app:a3}

Fix $i\ne i^\star$. Only the exploration pull can incur regret when the reference arm is optimal. Let
\[
 \mathcal M_i=\{m:a^{(m)}\le T,\ \widetilde I^{(m)}=i^\star,\ J^{(m)}=i\},
 \qquad
 \widetilde C_i=\mathbb E\sum_{m\in\mathcal M_i}\widetilde C^{(m)}.
\]
Thus $R_{\mathcal P^\star}\le\sum_{i\ne i^\star}\Delta_i\mathbb E|\mathcal M_i|$. We first bound the log evidence from above using the exploration probabilities. We then bound it from below using tilts near $\Delta_i$. The only extra cost of estimating the reference mean is proportional to the sum of $1/N^{(m)}$ over $\mathcal M_i$. We control this sum using smaller tilts.

\begin{lemma}[Upper bound on the log evidence]\label{lem:log-evidence-upper}
For any ordered pair $i\ne j$, let $\bar{\mathcal E}_{i,j}$ be its evidence after phase completion. Then
\begin{equation}\label{eq:evidence-upper}
 \mathbb E\log\bar{\mathcal E}_{i,j}
 \le\log\mathbb E\bar{\mathcal E}_{i,j}
 \le \tfrac{25}{4}+\log\!\bigl(1+2(e^{25/4}-1)T\bigr)
 \le\log T+O(1).
\end{equation}
\end{lemma}
\begin{proof}
For any pair $i\ne j$, condition on the history just before observing the exploration reward, including $J^{(m)}=i$, $\widetilde I^{(m)}=j$ and the current corruption vector. Integrating out the Gaussian noise of the exploration pull in \eqref{eq:challenge-update} gives an expected multiplier of
\[
 \exp\!\left\{\gamma\left(\min\!\left\{\bar X_{\mathrm R}^{(m)},1+\tfrac{1}{4\gamma}\right\}
 -\mu_i-\epsilon_{t^{(m)},i}\right)-\frac{\gamma^2}{2N^{(m)}}\right\}
 \le e^{25/4}.
\]
Here $\gamma\le2$ and $\mu_i,\epsilon_{t^{(m)},i}\ge-1$. On a round following $n$ reference pulls of $j$, the conditional probability of updating this pair is $h_n^{(m)}p_i^{(m)}$. By \eqref{eq:11} and \eqref{eq:12},
\[
 h_n^{(m)}p_i^{(m)}\mathcal E_{i,j}^{(m-1)}
 =h_n^{(m)}H^{(m)}\le2.
\]
Hence the conditional expected increase in evidence is at most $2(e^{25/4}-1)$ per round. The evidence starts at one and completing the last phase requires at most one more update. The multiplier bound holds for every realization of the reference rewards, so the expected final evidence is at most $e^{25/4}(1+2(e^{25/4}-1)T)$. Jensen's inequality proves \eqref{eq:evidence-upper}.
\end{proof}

Next we study a single update of $W_{i,i^\star}(\gamma)$. We use the mean log multiplier for tilts close to $\Delta_i$ and an inverse moment for smaller tilts.

Consider a phase with $\widetilde I^{(m)}=i^\star$. Conditional on $N^{(m)}=n$ and $J^{(m)}=i$, the average reference noise $\bar Z_{\mathrm R}^{(m)}$ and the exploration noise $Z_{\mathrm A}^{(m)}$ are independent centered Gaussians with variances $1/n$ and $1$. Indeed, the stopping coins and the draw from $p^{(m)}$ are independent of the Gaussian innovations given the starting history.

Write $Y_\gamma$ for the log multiplier in \eqref{eq:challenge-update}. With the same noises and all shifts removed, it becomes
\[
 Y_\gamma^0
 =\gamma\bigl(\Delta_i+\min\{\bar Z_{\mathrm R}^{(m)},u\}-Z_{\mathrm A}^{(m)}\bigr)
 -\tfrac{\gamma^2}{2}(1+1/n),
 \qquad u=1+\tfrac{1}{4\gamma}-\mu_{i^\star}\ge\tfrac{1}{4\gamma}.
\]

\begin{lemma}[Log multiplier bounds]\label{lem:log-multiplier}
For the update above, every $0<\gamma<2$ satisfies $|Y_\gamma-Y_\gamma^0|\le\gamma\widetilde C^{(m)}$. For each $n\ge1$,
\[
 \mathbb E^{(m)}[Y_\gamma^0\mid N^{(m)}=n,J^{(m)}=i]
 \ge \gamma\Delta_i-\tfrac12\gamma^2-\tfrac{3\gamma^2}{2n}.
\]
For $\Delta_i/64\le\gamma\le\Delta_i/32$, we also have
\[
 \mathbb E^{(m)}[e^{-Y_\gamma^0}\mid N^{(m)}=n,J^{(m)}=i]
 \le 1-\tfrac45\gamma\Delta_i.
\]
\end{lemma}
\begin{proof}
Clipping is one-Lipschitz, so $|Y_\gamma-Y_\gamma^0|\le\gamma\widetilde C^{(m)}$ pathwise. Moreover, $(z-u)_+\le z^2/(4u)$ bounds the expected loss from clipping the reference noise by $\gamma/n$. Subtracting the variance correction gives the first moment bound.

Fix $\gamma\in[\Delta_i/64,\Delta_i/32]$. On this interval the clean multiplier has an inverse moment strictly below one. To see this, note that
\[
 0\le e^{-\gamma\min\{z,u\}}-e^{-\gamma z}
 \le\gamma e^{-\gamma u}(z-u)_+.
\]
Using the clipping bound and the Gaussian exponential moments gives
\[
\begin{aligned}
 \mathbb E^{(m)}[e^{-Y_\gamma^0}\mid N^{(m)}=n,J^{(m)}=i]
 &\le e^{-\gamma\Delta_i+\gamma^2(1+1/(2n))}
       \bigl(e^{\gamma^2/(2n)}+e^{-1/4}\gamma^2/n\bigr)\\
 &\le e^{-\gamma\Delta_i+(2+e^{-1/4})\gamma^2}
 \le 1-\tfrac45\gamma\Delta_i .
\end{aligned}
\]
For the last step, use $1-e^{-y}\ge ye^{-y}$ for $y\ge0$, $\gamma\Delta_i\le1/8$ and $(1-2.8/32)e^{-1/8}>4/5$.
\end{proof}

\begin{lemma}[Exploration cost from the log evidence]\label{lem:exploration-cost}
For each $i\ne i^\star$, the exploration pulls in the completed phases satisfy
\begin{equation}\label{eq:exploration-cost}
\begin{aligned}
 \Delta_i\mathbb E|\mathcal M_i|
 &\le \frac{2}{\Delta_i}\mathbb E\log\bar{\mathcal E}_{i,i^\star}
 +3\Delta_i\mathbb E\sum_{m\in\mathcal M_i}\frac1{N^{(m)}}+2\widetilde C_i\\
 &\quad+O\!\left(\frac{\log\log(eT)+\log(2e/\Delta_i)}{\Delta_i}\right).
\end{aligned}
\end{equation}
\end{lemma}
\begin{proof}
Apply Lemma~\ref{lem:log-multiplier} at each update. The event $\{a^{(m)}\le T,\widetilde I^{(m)}=i^\star\}$ is known at phase start, so we may condition further on $N^{(m)}$ and $J^{(m)}$ before taking expectations. Let $\bar W_{i,i^\star}(\gamma)$ be the weight after phase completion. Summing over updates gives
\begin{equation}\label{eq:fixed-tilt}
 \mathbb E\log\bar W_{i,i^\star}(\gamma)
 \ge (\gamma\Delta_i-\tfrac12\gamma^2)\mathbb E|\mathcal M_i|
 -\tfrac32\gamma^2\mathbb E\sum_{m\in\mathcal M_i}\frac1{N^{(m)}}
 -\gamma\widetilde C_i.
\end{equation}
All logarithms used here are integrable. Indeed, $|Y_\gamma|\le12+2|\bar Z_{\mathrm R}^{(m)}|+2|Z_{\mathrm A}^{(m)}|$ uniformly in $\gamma$, and there are at most $T$ updates. Since the mixing density integrates to one, the same sum bounds the absolute log of the mixture and justifies exchanging expectation and integration below.

The gain $\gamma\Delta_i-\gamma^2/2$ is largest at $\gamma=\Delta_i$. Take $x=1/(2\sqrt{\log(eT)})$ and restrict the mixture to $[\Delta_i(1-x),\Delta_i]$. The density $\gamma/2$ is at least $\Delta_i/4$ there. Jensen's inequality therefore gives
\[
 \mathbb E\log\bar{\mathcal E}_{i,i^\star}
 \ge \frac{1}{x\Delta_i}\int_{\Delta_i(1-x)}^{\Delta_i}
       \mathbb E\log\bar W_{i,i^\star}(\gamma)\,d\gamma
      -\log\frac{4}{x\Delta_i^2}.
\]
The uniform averages of $\gamma$ and $\gamma^2$ on this interval are $\Delta_i(1-x/2)$ and $\Delta_i^2(1-x+x^2/3)$. Thus the average gain is $\Delta_i^2(1-x^2/3)/2$. Both $1-x/2$ and $1-x+x^2/3$ are at most $1-x^2/3$. Substituting \eqref{eq:fixed-tilt} into the mixture bound and rescaling by $2/(\Delta_i(1-x^2/3))$ gives \eqref{eq:exploration-cost}. Here the increase in the log-evidence term before rescaling is at most $O(1)$ by Lemma~\ref{lem:log-evidence-upper}, since $x^2\log(eT)=1/4$.
\end{proof}

\begin{lemma}[Cost of estimating the reference mean]\label{lem:reciprocal-cost}
For each $i\ne i^\star$, the reciprocal reference counts satisfy
\begin{equation}\label{eq:reciprocal-cost}
 \mathbb E\sum_{m\in\mathcal M_i}\frac1{N^{(m)}}
 \le \frac{5}{4\Delta_i}\widetilde C_i
 +O\!\left(\frac{\log(2e/\Delta_i)+\mathbb E\log(1\vee M^\star)}{\Delta_i^2}\right).
\end{equation}
\end{lemma}
\begin{proof}
To see the role of the sampling rule, let $k$ be the position of epoch $m$ among epochs with an optimal reference arm, counting the current epoch. This index is known at phase start. If $\mathcal E_{i,i^\star}^{(m-1)}>k^2$, then \eqref{eq:11} and \eqref{eq:15} give
\[
 p_i^{(m)}\mathbb E^{(m)}[1/N^{(m)}]
 =\frac{2H^{(m)}}{(H^{(m)}+4)\mathcal E_{i,i^\star}^{(m-1)}}
 \le\frac{2}{k^2}.
\]
These contributions are summable. When the evidence is at most $k^2$, we bound the number of exploration pulls by tracking the growth of weights at small tilts.

Fix $\gamma\in[\Delta_i/64,\Delta_i/32]$. Let $\omega_i=\int_{\Delta_i/64}^{\Delta_i/32}(\gamma/2)\,d\gamma$. For a weight $w>0$, consider
\[
 F_k(w)=\log\!\left(1+\frac{k^2}{\omega_i w}\right).
\]
This potential is large when $\omega_i w$ is small compared with $k^2$. The inverse moment bound in Lemma~\ref{lem:log-multiplier}, Jensen's inequality and $\log(1-y)\le-y$ give
\[
 \mathbb E^{(m)}[F_k(we^{Y_\gamma^0})\mid J^{(m)}=i]
 \le F_k(w)-\frac{4\gamma\Delta_i/5}{1+\omega_i w/k^2}.
\]
Since $z\mapsto F_k(e^z)$ is one-Lipschitz, replacing $Y_\gamma^0$ by $Y_\gamma$ costs at most $\gamma\widetilde C^{(m)}$. Taking $w=W_{i,i^\star}^{(m-1)}(\gamma)$ and averaging over $J^{(m)}$ yields
\[
 \frac{4\Delta_i}{5}\frac{p_i^{(m)}}{1+\omega_i w/k^2}
 \le \frac{F_k(w)-\mathbb E^{(m)}F_k(W_{i,i^\star}^{(m)}(\gamma))}{\gamma}
 +\mathbb E^{(m)}[\mathbf 1\{J^{(m)}=i\}\widetilde C^{(m)}].
\]

Average this inequality over the chosen interval with density $\gamma/(2\omega_i)$. The average of $\omega_i w$ is at most $\mathcal E_{i,i^\star}^{(m-1)}$. By convexity of $v\mapsto(1+v/k^2)^{-1}$, the average of $p_i^{(m)}/(1+\omega_i w/k^2)$ is at least $p_i^{(m)}/(1+\mathcal E_{i,i^\star}^{(m-1)}/k^2)$. When the evidence is at most $k^2$, this is at least $p_i^{(m)}/2$. Combining the two cases and using \eqref{eq:15}, we have
\[
 \mathbb E^{(m)}\!\left[\frac{\mathbf 1\{J^{(m)}=i\}}{N^{(m)}}\right]
 \le \frac{p_i^{(m)}}{1+\mathcal E_{i,i^\star}^{(m-1)}/k^2}+\frac{2}{k^2}.
\]

It remains to sum the potential decreases. For each fixed $\gamma$, the weight starts at one and stays unchanged between successive phases with an optimal reference arm. Since $F_k\ge0$ and $F_k(w)-F_{k-1}(w)\le2\log(k/(k-1))$ for $k\ge2$, the decreases telescope to at most
\[
 F_1(1)+2\log(1\vee M^\star)
 =\log(1+1/\omega_i)+2\log(1\vee M^\star).
\]
We may sum the conditional bounds in expectation because phase inclusion and the reference arm are known at phase start. Using $1/\gamma\le64/\Delta_i$, $\omega_i=3\Delta_i^2/16384$ and $\sum_{k\ge1}2/k^2<\infty$ proves \eqref{eq:reciprocal-cost}.
\end{proof}

\begin{proof}\textbf{of Lemma~\ref{lem:4}.}\enspace
Substituting the bound of Lemma~\ref{lem:reciprocal-cost} into \eqref{eq:exploration-cost} gives a coefficient of at most $2+3\cdot5/4<6$ on $\widetilde C_i$. Hence
\begin{equation}\label{eq:24}
\begin{aligned}
 R_{\mathcal P^\star}
 &\le \sum_{i\ne i^\star}\frac{2}{\Delta_i}\mathbb E\log\bar{\mathcal E}_{i,i^\star}
       +6\sum_{i\ne i^\star}\widetilde C_i\\
 &\quad+O\!\left(\sum_{i\ne i^\star}
 \frac{\log\log(eT)+\log(2e/\Delta_i)+\mathbb E\log(1\vee M^\star)}{\Delta_i}\right).
\end{aligned}
\end{equation}
Each included phase with an optimal reference arm contributes to exactly one $\widetilde C_i$. By \eqref{eq:21} and the absence of corruption after $T$,
\[
 6\sum_{i\ne i^\star}\widetilde C_i
 =6\mathbb E\!\sum_{\substack{m:\,a^{(m)}\le T\\ \widetilde I^{(m)}=i^\star}}\widetilde C^{(m)}
 \le3\mathbb E C_{\mathcal P^\star}.
\]
Together with Lemma~\ref{lem:log-evidence-upper}, this proves \eqref{eq:17}.
\end{proof}

\subsection{Proof of Lemma~\ref{lem:5}}\label{app:a4}

A phase with a suboptimal reference arm $j$ incurs an expected gap of $\Delta_j H^{(m)}+O(1)$. As in Part~III, we first bound the effect of corruption on the weight of $(i^\star,j)$ and then convert this bound into a decrease in $\mathcal V_j$.

\begin{lemma}[Weight update under adaptive corruption]\label{lem:corrupt-multiplier}
If $\widetilde I^{(m)}=j\ne i^\star$, then for each $0<\gamma<2$,
\[
\begin{aligned}
 &\mathbb E^{(m)}\!\left[
 \frac{W_{i^\star,j}^{(m)}(\gamma)}{W_{i^\star,j}^{(m-1)}(\gamma)}
 \,\middle|\,J^{(m)}=i^\star\right]\\
 &\quad\le e^{-\gamma\Delta_j}\left[1+\frac{e^{2\gamma}-1}{H^{(m)}+4}
 \left(\mathbb E^{(m)} C_{\mathcal P^{(m)}}+4+24\log 2\right)\right].
\end{aligned}
\]
In a clean phase the expected multiplier is at most $e^{-\gamma\Delta_j}$.
\end{lemma}
\begin{proof}
Only the choice $J^{(m)}=i^\star$ changes $\mathcal V_j$. To bound the corresponding multiplier, drop the upper clip in \eqref{eq:challenge-update} and integrate out the independent exploration noise. The difference between the two mean shifts is at most $\widetilde C^{(m)}$ in absolute value. With $\Lambda_\gamma=\exp\{\gamma\bar Z_{\mathrm R}^{(m)}-\gamma^2/(2N^{(m)})\}$, we obtain
\[
 \mathbb E^{(m)}\!\left[
 \frac{W_{i^\star,j}^{(m)}(\gamma)}{W_{i^\star,j}^{(m-1)}(\gamma)}
 \,\middle|\,J^{(m)}=i^\star\right]
 \le e^{-\gamma\Delta_j}\mathbb E^{(m)}\!\left[\Lambda_\gamma e^{\gamma\widetilde C^{(m)}}\right].
\]
Conditioning on $J^{(m)}=i^\star$ leaves the right-hand side unchanged. The reference noises and the final corruption vector are fixed before the fresh draw from $p^{(m)}$, and $\widetilde C^{(m)}$ uses the maximum corruption over arms. In a clean phase $\mathbb E^{(m)}\Lambda_\gamma=1$ gives the bound $e^{-\gamma\Delta_j}$ from Part~III. Under adaptive corruption, $\Lambda_\gamma$ and $\widetilde C^{(m)}$ can be dependent.

To apply Lemma~\ref{lem:tilt-shifts}, condition further on $N^{(m)}=n$. This fixes the stopping decisions without changing the law of the Gaussian innovations or the adversary's private randomness. Let $\mathcal F_0$ contain the starting history and the adversary's independent random seed, and let $\mathcal F_t=\sigma(\mathcal F_0,\xi_1,\ldots,\xi_t)$, where $\xi_t$ is the noise on the $t$th reference pull. Then $\xi_t$ is conditionally standard normal given $\mathcal F_{t-1}$. Since the first $n$ actions are reference pulls, $u_t=\lVert\epsilon_{a^{(m)}+t-1}\rVert_\infty$ is $\mathcal F_{t-1}$-measurable for $1\le t\le n+1$. In particular, $u_{n+1}$ may depend on all $n$ reference rewards.

Taking $x=\widetilde C^{(m)}/2$ in Lemma~\ref{lem:tilt-shifts}, averaging over $N^{(m)}$, and applying \eqref{eq:15} and \eqref{eq:21} gives
\[
\begin{aligned}
 \mathbb E^{(m)}\!\left[\Lambda_\gamma e^{\gamma\widetilde C^{(m)}}\right]
 &\le 1+(e^{2\gamma}-1)\left(\tfrac12\mathbb E^{(m)}\widetilde C^{(m)}
       +(2+12\log 2)\mathbb E^{(m)}[1/N^{(m)}]\right)\\
 &=1+\frac{e^{2\gamma}-1}{H^{(m)}+4}
       \left(\mathbb E^{(m)} C_{\mathcal P^{(m)}}+4+24\log 2\right).
\end{aligned}
\]
Substitution into the multiplier bound proves the claim.
\end{proof}

\begin{lemma}[Expected decrease in the potential]\label{lem:phase-drift}
If $\widetilde I^{(m)}=j\ne i^\star$, then the potential from Part~III of Section~\ref{sec:proof} satisfies
\[
 \Delta_j H^{(m)}
 \le \mathbb E^{(m)}\!\left[\mathcal V_j^{(m-1)}-\mathcal V_j^{(m)}\right]
 +\frac{e^4-1}{2}\,\mathbb E^{(m)} C_{\mathcal P^{(m)}}+O(1).
\]
\end{lemma}
\begin{proof}
Recall that $\mathcal V_j^{(m)}$ integrates $W_{i^\star,j}^{(m)}(\gamma)$ against $a(\gamma)(\gamma/2)\,d\gamma$. The identity $a(\gamma)(1-e^{-\gamma\Delta_j})=\Delta_j$ gives a clean decrease of at least $\Delta_j$ per unit weight. For the corruption term,
\[
 a(\gamma)e^{-\gamma\Delta_j}(e^{2\gamma}-1)
 =\frac{\Delta_j(e^{2\gamma}-1)}{e^{\gamma\Delta_j}-1}
 \le\frac{e^{2\gamma}-1}{\gamma}\le\frac{e^4-1}{2},
\]
where the last inequality follows from convexity of the exponential on $[0,4]$. Integrating the bound of Lemma~\ref{lem:corrupt-multiplier} and averaging over the alternative arm therefore yields
\[
\begin{aligned}
 &\mathbb E^{(m)}\!\left[\mathcal V_j^{(m-1)}-\mathcal V_j^{(m)}\right]\\
 &\quad\ge p_{i^\star}^{(m)}\mathcal E_{i^\star,j}^{(m-1)}
 \left[\Delta_j-\frac{e^4-1}{2}\,
 \frac{\mathbb E^{(m)} C_{\mathcal P^{(m)}}+4+24\log 2}{H^{(m)}+4}\right]\\
 &\quad\ge \Delta_j H^{(m)}-\frac{e^4-1}{2}\mathbb E^{(m)} C_{\mathcal P^{(m)}}-O(1).
\end{aligned}
\]
This proves \eqref{eq:clean-drift}, since $p_{i^\star}^{(m)}\mathcal E_{i^\star,j}^{(m-1)}=H^{(m)}$ and $H^{(m)}/(H^{(m)}+4)\le1$.
\end{proof}

\begin{proof}\textbf{of Lemma~\ref{lem:5}.}\enspace
Fix a phase with $\widetilde I^{(m)}=j\ne i^\star$ and condition on its starting history. By \eqref{eq:15}, the expected cumulative gap in this phase is bounded by
\[
 \mathbb E^{(m)}\sum_{t\in\mathcal P^{(m)}}\Delta_{I_t}
 \le \Delta_j(H^{(m)}+3)+2\le\Delta_j H^{(m)}+8.
\]

The uniform multiplier bound in the proof of Lemma~\ref{lem:log-evidence-upper} gives finite expectations for the evidence and potentials after any fixed number of epochs. Indeed, $\gamma a(\gamma)\le1+\gamma\Delta_j$ gives $\mathcal V_j^{(0)}\le1+\Delta_j\le3$. Also, \eqref{eq:11} bounds $H^{(m)}$ by any evidence score in its defining sum. We may therefore sum the conditional inequalities over the at most $T$ included phases.

For fixed $j$, multiply the inequality in Lemma~\ref{lem:phase-drift} by $\mathbf 1\{a^{(m)}\le T,\widetilde I^{(m)}=j\}$ and take expectations. The potential differences telescope because intervening epochs leave $\mathcal V_j$ unchanged. The final potential is nonnegative, so summing over $j\ne i^\star$ gives
\begin{equation}\label{eq:25}
 \mathbb E\!\sum_{\substack{m:\,a^{(m)}\le T\\\widetilde I^{(m)}\ne i^\star}}
 \Delta_{\widetilde I^{(m)}}H^{(m)}
 \le 3(K-1)+\tfrac{e^4-1}{2}\mathbb E C_{\mathcal P^-}+O(\mathbb E M^-).
\end{equation}
Adding at most $8\mathbb E M^-$ for the remaining regret in these phases proves \eqref{eq:18}.
\end{proof}

\subsection{Proof of Theorem~\ref{thm:explicit}}\label{app:a6}\label{app:a2}\label{app:a5}

We first use the base regret to control $\mathbb E M^-$ in Lemma~\ref{lem:5}. We then bound $\mathbb E\log M$ using only $R_{\mathcal S}+R_{\mathcal P^\star}$. This keeps the coefficient of $\mathbb E C_{\mathcal P^-}$ unchanged.

\begin{lemma}[Base regret and epoch counts]\label{lem:base-epochs}
Assumption~\ref{ass:aux} implies
\begin{equation}\label{eq:22}
 R_{\mathcal S}\le\alpha\sum_{i\ne i^\star}\frac{1+2\mathbb E\log M}{\Delta_i}
 +\beta\mathbb E C_{\mathcal S}.
\end{equation}
For every integer $m_0\ge0$, uniform sampling of the reference arm gives
\[
 \mathbb E M^-\le m_0+\frac{R_{\mathcal S}}{(m_0+1)\Delta_{\min}}.
\]
\end{lemma}
\begin{proof}
The number $S=|\mathcal S|$ of base rounds satisfies $1\le S\le T$ and $\{S\ge s\}=\{\tau_s\le T\}\in\mathcal H_{s-1}$. Applying Assumption~\ref{ass:aux} at $S$ and using $S\le M(M+1)/2\le M^2$ proves \eqref{eq:22}.

Let $\mathcal G_m$ denote the history immediately before the reference draw in epoch~$m$. Uniform sampling in \eqref{eq:10} gives
\begin{equation}\label{eq:23}
 \Pr(\widetilde I^{(m)}\ne i^\star\mid\mathcal G_m)
 =\frac1m\sum_{k=1}^m\mathbf 1\{I_k^{(m)}\ne i^\star\}
 \le\frac{1}{m\Delta_{\min}}\sum_{k=1}^m\Delta_{I_k^{(m)}}.
\end{equation}
The event $\{a^{(m)}\le T\}$ is known at this draw and ensures that all $m$ base pulls belong to $\mathcal S$. The first $m_0$ epochs contribute at most $m_0$ to $M^-$. For $m>m_0$, multiply \eqref{eq:23} by $\mathbf 1\{a^{(m)}\le T\}$ and take expectations. Since the base phases are disjoint and $1/m\le1/(m_0+1)$, their total contribution is at most $R_{\mathcal S}/((m_0+1)\Delta_{\min})$.
\end{proof}

\begin{lemma}[Logarithm of the epoch count]\label{lem:log-epochs}
Let $q=\sum_{i\ne i^\star}(1+\alpha)/\Delta_i$. For any fixed absolute constant $c\ge1$ and $0<\lambda\le1/2$,
\[
\begin{aligned}
 cq\,\mathbb E\log M
 &\le \frac{\lambda}{2\log(eT)}(R_{\mathcal S}+R_{\mathcal P^\star})\\
 &\quad+O\!\left(\sum_{i\ne i^\star}\frac{1+\alpha}{\Delta_i}
 \log\!\left(\frac{eK(1+\alpha)\log(eT)}{\Delta_i}\right)
 +\frac{1}{\lambda\Delta_{\min}}\right).
\end{aligned}
\]
The implicit constant depends only on $c$.
\end{lemma}
\begin{proof}
Every completed epoch contains either a suboptimal base pull or an exploration pull with an optimal reference arm. Thus the first inequality in \eqref{eq:14} gives
\[
 \mathbb E\log M\le\log\!\left(1+\frac{R_{\mathcal S}+R_{\mathcal P^\star}}{\Delta_{\min}}\right).
\]
We need a coefficient of order $1/\log(eT)$ on regret to preserve the leading term, and of order $\lambda$ to control the cost of corruption. Set $\theta=\lambda/(2\log(eT))$. Using $\log(1+x)\le\log(1+y)+x/y$ for $x\ge0$ and $y>0$ gives
\[
 cq\,\mathbb E\log M
 \le \theta(R_{\mathcal S}+R_{\mathcal P^\star})
 +cq\log\!\left(1+\frac{2cq\log(eT)}{\lambda\Delta_{\min}}\right).
\]
To bound the last term, use $1+ab\le(1+a)(1+b)$ and $\log(1+b)\le b$ for $a,b\ge0$. This gives
\[
 q\log\!\left(1+\frac{2cq\log(eT)}{\lambda\Delta_{\min}}\right)
 \le q\log\!\left(1+2cq^2\log(eT)\right)+\frac{1}{\lambda\Delta_{\min}}.
\]
The sum over arms in the statement absorbs the first term. Indeed, convexity of $x\mapsto x\log x$ gives
\[
 \sum_{i\ne i^\star}\frac{1+\alpha}{\Delta_i}
 \log\!\left(\frac{eK(1+\alpha)\log(eT)}{\Delta_i}\right)
 \ge q\log\!\left(\frac{eKq\log(eT)}{K-1}\right).
\]
Since $q\ge(K-1)/2$ and $K\ge2$, the logarithm on the right is at least $1+\log(1\vee q)+\log\log(eT)$. This controls $\log(1+2cq^2\log(eT))$ up to an absolute factor, and the sum also absorbs $K$ and $q$.
\end{proof}

\begin{proof}\textbf{of Theorem~\ref{thm:explicit}.}\enspace
By Part~I of Section~\ref{sec:proof},
\[
 R_T=R_{\mathcal S}+R_{\mathcal P^\star}+R_{\mathcal P^-}.
\]

We choose $m_0$ in Lemma~\ref{lem:base-epochs} so that bounding $\mathbb E M^-$ increases the coefficient of $\mathbb E C_{\mathcal S}$ by at most $\rho/2$, leaving the other half for the logarithmic term. Let $c_0$ be an absolute constant bounding the remainder in \eqref{eq:18} by $c_0(K+\mathbb E M^-)$, and take
\[
 \lambda=\frac{\rho\wedge1}{2(1+\beta)},\qquad
 m_0=\left\lceil\frac{c_0}{\lambda\Delta_{\min}}\right\rceil .
\]
By Lemma~\ref{lem:base-epochs}, $c_0\mathbb E M^-\le\lambda R_{\mathcal S}+O(1/(\lambda\Delta_{\min}))$. Lemma~\ref{lem:5} yields
\begin{equation}\label{eq:26}
 R_T\le (1+\lambda)R_{\mathcal S}+R_{\mathcal P^\star}
 +\frac{e^4-1}{2}\mathbb E C_{\mathcal P^-}
 +O\!\left(K+\frac{1}{\lambda\Delta_{\min}}\right).
\end{equation}

Write $q=\sum_{i\ne i^\star}(1+\alpha)/\Delta_i$. Combining \eqref{eq:22} with Lemma~\ref{lem:4} and using $1\vee M^\star\le M$ and $\lambda\le1/2$ gives, for an absolute constant $c\ge1$,
\begin{equation}\label{eq:27}
\begin{aligned}
 (1+\lambda)R_{\mathcal S}+R_{\mathcal P^\star}
 &\le\sum_{i\ne i^\star}\frac{2\log T}{\Delta_i}
 +(1+\lambda)\beta\mathbb E C_{\mathcal S}+3\mathbb E C_{\mathcal P^\star}\\
 &\quad+cq\,\mathbb E\log M
 +O\!\left(\sum_{i\ne i^\star}\frac{1+\alpha}{\Delta_i}
 \log\!\left(\frac{eK(1+\alpha)\log(eT)}{\Delta_i}\right)\right).
\end{aligned}
\end{equation}

Apply Lemma~\ref{lem:log-epochs} with this $c$ and $\lambda$, and set $\theta=\lambda/(2\log(eT))$. Move $\theta(R_{\mathcal S}+R_{\mathcal P^\star})$ to the left of \eqref{eq:27}. The resulting left-hand side is at least $(1-\theta)((1+\lambda)R_{\mathcal S}+R_{\mathcal P^\star})$. Dividing by $1-\theta$ adds only $O(q)$ to the leading term since $\theta\log(eT)\le1/4$. For the corruption terms, $\theta\le\lambda/2\le1/4$ gives
\[
 \frac{3}{1-\theta}\le4,\qquad
 \frac{(1+\lambda)\beta}{1-\theta}
 =\beta+\frac{(\lambda+\theta)\beta}{1-\theta}
 \le\beta+2\lambda\beta\le\beta+\rho.
\]
Substituting into \eqref{eq:26} and using $C_T=C_{\mathcal S}+C_{\mathcal P^\star}+C_{\mathcal P^-}$ yields
\[
\begin{aligned}
 R_T
 &\le \sum_{i\ne i^\star}\frac{2\log T}{\Delta_i}
 +\left[\frac{e^4-1}{2}\vee(\beta+\rho)\right]\mathbb E C_T\\
 &\quad+O\!\left(\sum_{i\ne i^\star}\frac{1+\alpha}{\Delta_i}
 \log\!\left(\frac{eK(1+\alpha)\log(eT)}{\Delta_i}\right)
 +\frac{1+\beta}{\Delta_{\min}(\rho\wedge1)}\right).
\end{aligned}
\]
Rounding $(e^4-1)/2$ up to $27$ proves \eqref{eq:3}.
\end{proof}

\begin{corollary}[Sign-loss Tsallis-INF]\label{cor:sign-loss-upper}
Under the conditions of Theorem~\ref{thm:explicit}, \textup{\textsc{PES}} with the sign-loss variant of Tsallis-INF in Appendix~\ref{app:tsallis-gaussian} satisfies
\[
 R_T\le\sum_{i\ne i^\star}\frac{2\log T}{\Delta_i}
 +\frac{e^4-1}{2}\,\mathbb E C_T
 +O\!\left(\sum_{i\ne i^\star}\frac{1}{\Delta_i}
 \log\!\left(\frac{eK\log(eT)}{\Delta_i}\right)\right).
\]
\end{corollary}
\begin{proof}
Before rounding in the proof of Theorem~\ref{thm:explicit}, any $\beta<(e^4-1)/2$ permits $\rho=(e^4-1)/2-\beta$. For sign-loss Tsallis-INF, $\alpha<620$ and $\beta<6.6$, so $\rho=1$ already gives the coefficient $(e^4-1)/2$. The sum over arms absorbs the remaining $O(1/\Delta_{\min})$ term since $1/\Delta_{\min}\le\sum_{i\ne i^\star}1/\Delta_i$.
\end{proof}

\section{Lower Bounds and Sharpness}\label{app:c}

We compare two environments using the same algorithm, horizon input (if any), and known parameter range. The learner observes neither the corruption vectors nor the corruption budget.

\subsection{Gaussian lower bound under adaptive corruption}\label{app:c1}

We prove Lemma~\ref{lem:leading} by a change of measure.

\begin{proof}

Fix $i\ne i^\star$ and $0<\zeta<1-\mu_{i^\star}$. Form a clean alternative $\nu$ by raising only arm $i$ to $\nu_i=\mu_{i^\star}+\zeta$. Write $d=\nu_i-\mu_i=\Delta_i+\zeta$ and $N_i(T)=\sum_{t=1}^T\mathbf 1\{I_t=i\}$. Let $P_T$ denote the law of the learner's history under the corrupted instance $\mu$ and $Q_T$ its law under the clean alternative $\nu$.

To handle randomized corruption, augment both histories with the learner's randomization and the adversary's proposed corruption vectors. Under $Q_T$, generate these vectors from the same conditional rule as under $P_T$, but ignore them when drawing rewards. This leaves the learner's law under $Q_T$ unchanged. The augmented laws thus differ only in their conditional reward distributions. By data processing, the chain rule for relative entropy, and the unit Gaussian variance,
\[
\begin{aligned}
 \operatorname{KL}(P_T\|Q_T)
 &\le \frac12\mathbb E_{P_T}\sum_{t=1}^T
       \bigl(\epsilon_{t,I_t}-d\,\mathbf 1\{I_t=i\}\bigr)^2\\
 &\le \frac{d^2}{2}\mathbb E_{P_T}N_i(T)
       +\bigl(d+\tfrac12\bigr)\mathbb E_{P_T}C_T .
\end{aligned}
\]
Here expectations involving the corruption vectors use the augmented law. The last inequality follows from $|\epsilon_{t,I_t}|\le\lVert\epsilon_t\rVert_\infty\le1$. Thus corruption can contribute at most $o(\log T)$ to the information bound.

If $\liminf_{T\to\infty}\mathbb E_{P_T}N_i(T)/\log T$ is infinite, the desired pull bound is immediate. Otherwise, take a subsequence attaining this finite lower limit. Along it, $\mathbb E_{P_T}N_i(T)=O(\log T)$. Under $Q_T$, every other arm has gap at least $\zeta$, so logarithmic clean regret gives $\mathbb E_{Q_T}[T-N_i(T)]=O(\log T)$. For $E_T=\{N_i(T)<T/2\}$, Markov's inequality therefore yields
\[
 P_T(E_T)=1-O(\log T/T),\qquad Q_T(E_T)=O(\log T/T).
\]
Data processing and the binary relative entropy bound $\operatorname{kl}(p,q)\ge p\log(1/q)-\log 2$ give
\[
 \operatorname{KL}(P_T\|Q_T)\ge
 \operatorname{kl}\bigl(P_T(E_T),Q_T(E_T)\bigr)\ge (1-o(1))\log T.
\]
Combining the bounds along the subsequence gives
\[
 \liminf_{T\to\infty}\frac{\mathbb E_{P_T}N_i(T)}{\log T}
 \ge \frac{2}{(\Delta_i+\zeta)^2}.
\]
Letting $\zeta\downarrow0$, multiplying by $\Delta_i$, and summing over suboptimal arms yields
\[
 \liminf_{T\to\infty}\frac{R_T}{\log T}
 \ge \sum_{i\ne i^\star}\frac{2}{\Delta_i}.
\]
\end{proof}

\subsection{A universal lower bound of two on the corruption coefficient}\label{app:c2}

Corruption imposes a separate cost, even with two arms and a deterministic budget.

\begin{proposition}[Necessary corruption coefficient]\label{prop:necessary}
\setlength{\emergencystretch}{1em}
Fix any two-arm bandit algorithm that may know $T$ but receives no corruption side information.
Suppose that for each fixed instance $\nu\in(-1,1)^2$ with a unique best arm, there exists a finite constant $c_\nu$ such that the algorithm's clean regret satisfies $R_T^{\mathrm{clean}}(\nu)\le c_\nu\log(eT)$ for every horizon $T\ge1$.
Suppose further that there is a constant $\kappa$ such that, for every such true instance $\mu$, there exists $f_\mu(T)=O_\mu(\log T)$, independent of the adversary, for which
\[
 R_T\le f_\mu(T)+\kappa\mathbb{E} C_T
\]
holds for every admissible adversary and horizon. Then $\kappa\ge 2$.
\end{proposition}

\begin{proof}

Take the fixed true instance $\mu=(1/2,-1/2)$ and a fixed $\zeta\in(0,1/2)$. Let the misleading clean instance be $\nu=(-\zeta,\zeta)$, and put $d=1/2+\zeta<1$. For a sufficiently large horizon $T$, choose $n=\lfloor\sqrt{T}/d\rfloor$. On rounds $1,\ldots,n$, set
\[
  \epsilon_t=(-d,d),
\]
and set all subsequent corruption to zero. This deterministic schedule defines an admissible oblivious adversary. For all sufficiently large $T$, we have $n\le T$. Its deterministic budget is $C_T=dn=\sqrt{T}+O(1)$.

Through round $n$, the algorithm induces the same interaction law as on the clean instance $\nu$ because corruption shifts the Gaussian means to $\nu$ and both environments use independent unit Gaussian noise. Let $N_1(s)$ count pulls of arm~1 through round $s$ in the clean run with the same horizon $T$. On $\nu$ the gap of arm~1 is $2\zeta$, so \[ \mathbb E_\nu N_1(n)\le \mathbb E_\nu N_1(T)=\frac{R_T^{\mathrm{clean}}(\nu)}{2\zeta}\le\frac{c_\nu\log(eT)}{2\zeta}. \]

In the true instance, arm~2 incurs regret one per pull. Hence the corrupted run satisfies
\[
  R_T\ge n-\frac{c_\nu\log(eT)}{2\zeta}.
\]
Combining this inequality with the assumed upper bound and $C_T=dn$ gives
\[
  \kappa\ge\frac{R_T-f_\mu(T)}{C_T}\ge\frac{1}{d}-\frac{c_\nu\log(eT)/(2\zeta)+f_\mu(T)}{C_T}.
\]
For fixed $\zeta$, the constant $c_\nu$ is finite and $f_\mu(T)=O_\mu(\log T)$. Since $C_T\sim\sqrt T$, taking $T\to\infty$ gives $\kappa\ge 1/(1/2+\zeta)$. Letting $\zeta\downarrow0$ now gives $\kappa\ge2$.
\end{proof}

The construction also works with any budget scale $b_T=\omega(\log T)$ and $b_T=o(T)$ by taking $n=\lfloor b_T/d\rfloor$.

The factor two comes from lowering the best mean and raising the other mean by the same amount, which changes their gap by twice the per-round cost. The optimal coefficient over all algorithms remains open.

\subsection{Impossibility at logarithmic expected corruption}\label{app:log-corruption}

The condition $\mathbb E C_T=o(\log T)$ in \eqref{eq:4} is sharp for a guarantee uniform over adaptive adversaries. Even an arbitrarily small positive multiple of $\log T$ in expected corruption can increase the leading regret coefficient. The key is to make the regret incurred during a misleading prefix add to the cost of exploration after the prefix.

\begin{theorem}[Failure of the clean asymptotic constant]\label{thm:log-corruption}
Fix a two-arm bandit algorithm with $O_\nu(\log T)$ regret on every fixed clean instance $\nu\in(-1,1)^2$ with a unique best arm. The algorithm may know $T$ but receives no corruption information. For every $\Delta\in(0,2)$, $c>0$, and $\varepsilon\in(0,2)$, on the instance $\mu=(\Delta/2,-\Delta/2)$ there exists a randomized oblivious adversary, independent of the horizon, such that
\[
 \mathbb E C_T=c\log T+O(1)
 \qquad\text{and}\qquad
 \liminf_{T\to\infty}\frac{R_T}{\log T}
 \ge \frac{2}{\Delta}+(2-\varepsilon)c.
\]
Moreover, $\sup_T C_T<\infty$ almost surely.
\end{theorem}

\begin{proof}
Choose $\zeta>0$ small enough that $d=\Delta/2+\zeta<1$ and $\Delta/d\ge 2-\varepsilon$. Before play, independently of the learner and reward noise, draw a nonnegative integer $L$ with tail probabilities
\[
 w_t:=\Pr(L\ge t)=\min\{1,c/(dt)\},\qquad t\ge1.
\]
Set $\epsilon_t=(-d,d)$ for $t\le L$ and $\epsilon_t=0$ thereafter. The corruption process is predictable because $L$ is drawn before play. Since $w_t\to0$, $L$ is finite almost surely. Yet $C_T=d\min\{L,T\}$ satisfies
\[
 \mathbb E C_T=d\sum_{t=1}^T w_t=c\log T+O(1).
\]

\paragraph{Regret during the prefix.}
Conditional on $L\ge t$, the history through round $t$ has the same law as on the clean instance $\nu=(-\zeta,\zeta)$ with the same horizon input. Write $p_{t,T}=\Pr_\nu(I_t=1)$ for this clean run. Arm~1 has gap $2\zeta$ under $\nu$, so $\sum_{t=1}^T p_{t,T}=O_\nu(\log T)$. With $n_0=\lceil\log T\rceil$ and $T\ge3$,
\[
 \sum_{t=1}^T w_t p_{t,T}
 \le \frac{c}{d}\sum_{t=1}^{n_0}\frac1t
      +\frac{c}{d n_0}\sum_{t=n_0+1}^T p_{t,T}
 =O(\log\log T).
\]
Under $\mu$, each pull of arm~2 incurs regret $\Delta$. Thus the expected regret during the prefix is
\[
 R_T^{\mathrm{pre}}
 :=\Delta\sum_{t=1}^T\Pr(L\ge t,I_t=2)
 =\Delta\sum_{t=1}^T w_t(1-p_{t,T})
 =\frac{\Delta c}{d}\log T+o(\log T).
\]

\paragraph{Regret after the prefix.}
For each fixed $\ell$ in the support of $L$, conditioning on $L=\ell$ gives exactly the experiment with a deterministic attack on the first $\ell$ rounds. Its budget is at most $d\ell$ for every $T$. The lower bound in Appendix~\ref{app:c1} therefore applies to the conditional experiment. The clean alternatives used there are interior instances because $\Delta/2<1$. Removing the first $\ell$ rounds costs at most $\Delta\ell$, so
\[
 R_T^{\mathrm{post}}(\ell):=\Delta\,\mathbb E\!\left[
   \sum_{t=1}^T\mathbf 1\{t>\ell,\,I_t=2\}\,\middle|\,L=\ell\right],
\]
and hence
\[
 \liminf_{T\to\infty}\frac{R_T^{\mathrm{post}}(\ell)}{\log T}\ge\frac{2}{\Delta}.
\]
The law of $L$ is independent of $T$. Since $R_T^{\mathrm{post}}(\ell)\ge0$, Fatou's lemma gives
\[
 \liminf_{T\to\infty}\frac{\mathbb E[R_T^{\mathrm{post}}(L)]}{\log T}
 \ge \mathbb E\!\left[\liminf_{T\to\infty}\frac{R_T^{\mathrm{post}}(L)}{\log T}\right]
 \ge \frac{2}{\Delta}.
\]
Combining $R_T=R_T^{\mathrm{pre}}+\mathbb E[R_T^{\mathrm{post}}(L)]$ with $\Delta/d\ge2-\varepsilon$ proves the claim.
\end{proof}

The random bound $dL$ has infinite mean. Thus even $C_T=o(\log T)$ almost surely does not suffice for \eqref{eq:4}. This construction leaves open the case of a deterministic cap $C_T\le c\log(eT)$ enforced on every sample path.

%% file: tsallis-gaussian.tex
\clearpage
\section{Tsallis-INF for Gaussian Bandits under Adaptive Corruption}
\label{app:tsallis-gaussian}

We establish the stopping-time regret guarantee stated in Section~\ref{sec:lower} for the sign-loss variant of Tsallis-INF. The argument adapts the stability and self-bounding analysis of \citet{zimmert2021} to the random number of base rounds in \textsc{PES}. We then quantify the information lost by retaining only the sign of a Gaussian observation.

\subsection{The sign-loss reduction}

Write $A_s=I_{\tau_s}$ and let $\mathcal Q$ be the probability simplex on the $K$ arms. At base round $s$, the learner draws $A_s$ from $q_s$ and records $\ell_s=\mathbf 1\{X_{\tau_s}<0\}$. With $e_i$ the $i$th coordinate vector, its updates are
\[
 F(q)=-4\sum_i\sqrt{q_i},\qquad
 q_s=\arg\min_{q\in\mathcal Q}
 \bigl\{\langle q,L_{s-1}\rangle+\sqrt{s}\,F(q)\bigr\},
 \qquad
 L_s=L_{s-1}+\widehat\ell_s,
\]
where $L_0=0$ and $\widehat\ell_s=\ell_s e_{A_s}/q_{s,A_s}$. Strict convexity gives uniqueness, and the derivative of $-4\sqrt{x}$ tends to $-\infty$ at zero, so all coordinates of $q_s$ are positive. Pairwise sampling rounds leave $L_s$ and the base round index $s$ unchanged.

\begin{proposition}\label{prop:tsallis-gaussian}
Let $S\ge1$ be any bounded integer-valued stopping time satisfying the measurability condition in Assumption~\ref{ass:aux}, and set $\mathcal S=\{\tau_1,\ldots,\tau_S\}$. For every adaptive adversary, the learner above satisfies
\[
 R_{\mathcal S}:=\mathbb E\sum_{s=1}^{S}\Delta_{A_s}
 \le 72\pi e\sum_{i\ne i^\star}\frac{\mathbb E\log(eS)}{\Delta_i}
       +4\sqrt e\,\mathbb E C_{\mathcal S}.
\]
\end{proposition}

Let $\mathbb E_s^{\mathrm{base}}$ denote conditional expectation given the full history just before the draw, including the current corruption vector and any intervening pairwise sampling phases. The predictability of the corruption process and the learner's fresh randomization give
\[
 \mathbb E_s^{\mathrm{base}}\widehat\ell_{s,i}=\bar\ell_{s,i}
 :=\Phi(-\mu_i-\epsilon_{\tau_s,i}),
\]
where $\Phi$ and $\phi$ are the standard normal distribution function and density. Set $a=\phi(1)$, $b=\phi(0)$ and $c_s=\|\epsilon_{\tau_s}\|_\infty$. The clean means lie in $[-1,1]$, so
\[
 \Phi(-\mu_i)-\Phi(-\mu_{i^\star})
 =\int_{\mu_i}^{\mu_{i^\star}}\phi(x)\,dx\ge a\Delta_i.
\]
Since $\phi\le b$ on the entire real line, corruption changes the corresponding sign-loss probability by at most $bc_s$, even if the corrupted mean leaves $[-1,1]$. Thus
\begin{equation}\label{eq:tsallis-transfer}
 \mathbb E_s^{\mathrm{base}}\langle q_s-e_{i^\star},\widehat\ell_s\rangle
 =\sum_i q_{s,i}(\bar\ell_{s,i}-\bar\ell_{s,i^\star})
 \ge a\sum_i q_{s,i}\Delta_i-2bc_s.
\end{equation}

\subsection{Stability and the random number of base rounds}

Define $G_s(L)=\min_{q\in\mathcal Q}\{\langle q,L\rangle+\sqrt{s}\,F(q)\}$, with $G_0(0)=0$, and write
\[
 D_s=\langle q_s,\widehat\ell_s\rangle
      +G_s(L_{s-1})-G_s(L_s).
\]
We first show that
\begin{equation}\label{eq:tsallis-stability}
 \mathbb E_s^{\mathrm{base}} D_s\le\frac{2}{\sqrt{s}}\sum_{i\ne i^\star}\sqrt{q_{s,i}}.
\end{equation}
For this calculation, put $q=q_s$, $\eta=1/\sqrt{s}$ and $v=\widehat\ell_s-\ell_s\mathbf 1$, where $\mathbf 1$ is the all-ones vector. Centering leaves every inner product with $q-u$ unchanged for $u\in\mathcal Q$. By first-order optimality at $q$ and the identity
\[
 F(u)-F(q)-\langle\nabla F(q),u-q\rangle
 =2\sum_i\frac{(\sqrt{u_i}-\sqrt{q_i})^2}{\sqrt{q_i}},
\]
we have
\[
 D_s=\max_{u\in\mathcal Q}
 \sum_i\left[(q_i-u_i)v_i
       -\frac{2(\sqrt{u_i}-\sqrt{q_i})^2}{\eta\sqrt{q_i}}\right].
\]
Putting $z=\sqrt{u_i}-\sqrt{q_i}$, the $i$th summand is bounded above by
\[
 \max_{z\in\mathbb R}
 \left\{-2\sqrt{q_i}v_i z-
 \left(v_i+\frac{2}{\eta\sqrt{q_i}}\right)z^2\right\}
 =\frac{\eta q_i^{3/2}v_i^2}{2+\eta\sqrt{q_i}v_i}
 \le\eta q_i^{3/2}v_i^2,
\]
since $v_i\ge-1$ and $\eta\le1$. As $\ell_s\in[0,1]$,
\[
 \mathbb E_s^{\mathrm{base}} v_i^2\le q_i(1/q_i-1)^2+1-q_i=(1-q_i)/q_i.
\]
It follows that $\mathbb E_s^{\mathrm{base}} D_s\le\eta\sum_i\sqrt{q_i}(1-q_i)$. The term for $i^\star$ is at most $1-q_{i^\star}=\sum_{i\ne i^\star}q_i$, proving~\eqref{eq:tsallis-stability}.

\paragraph{Regularization penalty.}
For any integer $n\ge1$, summing the definition of $D_s$ and using
$G_n(L_n)\le\langle e_{i^\star},L_n\rangle+\sqrt n F(e_{i^\star})$ gives the pathwise bound
\begin{align*}
 \sum_{s=1}^n\langle q_s-e_{i^\star},\widehat\ell_s\rangle
 &\le \sum_{s=1}^n D_s
 +\sum_{s=1}^n(\sqrt{s}-\sqrt{s-1})\bigl(F(e_{i^\star})-F(q_s)\bigr)\\
 &\le \sum_{s=1}^n D_s+
 4\sum_{s=1}^n\frac{1}{\sqrt{s}}\sum_{i\ne i^\star}\sqrt{q_{s,i}} .
\end{align*}
Indeed, using $q_s$ as a candidate in $G_{s-1}(L_{s-1})$ gives
\[
 G_s(L_{s-1})-G_{s-1}(L_{s-1})\ge(\sqrt{s}-\sqrt{s-1})F(q_s).
\]
The last step uses $\sqrt{s}-\sqrt{s-1}\le1/\sqrt{s}$ and $\sqrt{q_{s,i^\star}}\le1$.

\paragraph{Proof of Proposition~\ref{prop:tsallis-gaussian}.}
The pathwise bound holds at $n=S$. Since $\{S\ge s\}$ is known before the draw, we can multiply each conditional inequality by $\mathbf 1\{S\ge s\}$ and then take expectations. In particular,
$R_{\mathcal S}=\mathbb E\sum_{s=1}^S\sum_i q_{s,i}\Delta_i$.
Combining~\eqref{eq:tsallis-transfer} and~\eqref{eq:tsallis-stability} with the regularization penalty yields
\[
 aR_{\mathcal S}-2b\,\mathbb E C_{\mathcal S}
 \le 6\,\mathbb E\sum_{s=1}^S\sum_{i\ne i^\star}\sqrt{q_{s,i}/s}.
\]
For $i\ne i^\star$, Young's inequality gives
\[
 6\sqrt{q_{s,i}/s}\le \frac{a\Delta_i}{2}q_{s,i}
                      +\frac{18}{a\Delta_i s}.
\]
Moving the first term to the left and using $\sum_{s=1}^S1/s\le\log(eS)$ pathwise gives
\[
 R_{\mathcal S}\le
 \frac{36}{a^2}\sum_{i\ne i^\star}\frac{\mathbb E\log(eS)}{\Delta_i}
 +\frac{4b}{a}\,\mathbb E C_{\mathcal S}.
\]
Substitution gives $36/a^2=72\pi e$ and $4b/a=4\sqrt e$, as claimed.

\subsection{Information lost by observing only signs}

Consider the clean instance $(\Delta,0)$, with $0<\Delta<1$. An alternative that makes arm~2 optimal raises its mean to $x\in(\Delta,1)$ and leaves arm~1 unchanged. As $x\downarrow\Delta$, the information per pull of arm~2 tends to
\[
 I_{\mathrm{full}}(\Delta)=\frac{\Delta^2}{2},\qquad
 I_{\mathrm{sign}}(\Delta)=\operatorname{kl}\bigl(1/2,\Phi(-\Delta)\bigr)
 =-\frac12\log\!\bigl(4\Phi(\Delta)(1-\Phi(\Delta))\bigr),
\]
where $\operatorname{kl}$ denotes binary relative entropy. The second arm has sign-loss probability $1/2$ under the original instance and $\Phi(-x)$ under the alternative. Since $\Phi(\Delta)=1/2+\phi(0)\Delta+O(\Delta^3)$,
\[
 I_{\mathrm{sign}}(\Delta)=\frac{\Delta^2}{\pi}+O(\Delta^4),
 \qquad
 \lim_{\Delta\downarrow0}\frac{I_{\mathrm{sign}}(\Delta)}{I_{\mathrm{full}}(\Delta)}
 =\frac{2}{\pi}.
\]
By the change-of-measure bound of \citet{lai1985}, any sign-only algorithm that is uniformly efficient on all clean instances must satisfy
$\liminf_{T\to\infty}R_T/\log T\ge\Delta/I_{\mathrm{sign}}(\Delta)$.
The ratio of this lower bound to the Gaussian benchmark $2/\Delta$ tends to $\pi/2$ as $\Delta\downarrow0$. This comparison concerns the information available to any sign-only learner. In \textsc{PES}, the base algorithm uses only reward signs, while the pairwise sampling phase uses the full Gaussian observations.

%% file: references.bib
@inproceedings{kaufmann2012,
  author    = {Emilie Kaufmann and Nathaniel Korda and R{\'e}mi Munos},
  title     = {{Thompson} Sampling: An Asymptotically Optimal Finite-Time Analysis},
  booktitle = {Algorithmic Learning Theory},
  year      = {2012},
  doi       = {10.1007/978-3-642-34106-9_18}
}

@article{cappe2013,
  author  = {Olivier Capp{\'e} and Aur{\'e}lien Garivier and Odalric-Ambrym Maillard and R{\'e}mi Munos and Gilles Stoltz},
  title   = {{Kullback--Leibler} Upper Confidence Bounds for Optimal Sequential Allocation},
  journal = {The Annals of Statistics},
  volume  = {41},
  number  = {3},
  pages   = {1516--1541},
  year    = {2013},
  doi     = {10.1214/13-AOS1119}
}

@inproceedings{garivier2011,
  author    = {Aur{\'e}lien Garivier and Olivier Capp{\'e}},
  title     = {The {KL-UCB} Algorithm for Bounded Stochastic Bandits and Beyond},
  booktitle = {Proceedings of the 24th Annual Conference on Learning Theory},
  series    = {Proceedings of Machine Learning Research},
  volume    = {19},
  pages     = {359--376},
  publisher = {PMLR},
  year      = {2011},
  url       = {https://proceedings.mlr.press/v19/garivier11a.html}
}

@inproceedings{gupta2019,
  author    = {Anupam Gupta and Tomer Koren and Kunal Talwar},
  title     = {Better Algorithms for Stochastic Bandits with Adversarial Corruptions},
  booktitle = {Proceedings of the Thirty-Second Conference on Learning Theory},
  series    = {Proceedings of Machine Learning Research},
  volume    = {99},
  pages     = {1562--1578},
  publisher = {PMLR},
  year      = {2019},
  url       = {https://proceedings.mlr.press/v99/gupta19a.html}
}

@article{lai1985,
  author  = {T. L. Lai and Herbert Robbins},
  title   = {Asymptotically Efficient Adaptive Allocation Rules},
  journal = {Advances in Applied Mathematics},
  volume  = {6},
  number  = {1},
  pages   = {4--22},
  year    = {1985},
  doi     = {10.1016/0196-8858(85)90002-8}
}

@inproceedings{lee2021,
  author    = {Chung-Wei Lee and Haipeng Luo and Chen-Yu Wei and Mengxiao Zhang and Xiaojin Zhang},
  title     = {Achieving Near Instance-Optimality and Minimax-Optimality in Stochastic and Adversarial Linear Bandits Simultaneously},
  booktitle = {Proceedings of the 38th International Conference on Machine Learning},
  series    = {Proceedings of Machine Learning Research},
  volume    = {139},
  pages     = {6142--6151},
  publisher = {PMLR},
  year      = {2021},
  url       = {https://proceedings.mlr.press/v139/lee21h.html}
}

@inproceedings{xu2026,
  author    = {Yinglun Xu and Zhiwei Wang and Gagandeep Singh},
  title     = {Corruption Robust {Thompson} Sampling for {Gaussian} Bandits},
  booktitle = {Proceedings of the 29th International Conference on Artificial Intelligence and Statistics},
  series    = {Proceedings of Machine Learning Research},
  volume    = {300},
  pages     = {307--315},
  publisher = {PMLR},
  year      = {2026},
  url       = {https://proceedings.mlr.press/v300/xu26b.html}
}

@article{zhao2026,
  author  = {Canzhe Zhao and Vincent Y. F. Tan},
  title   = {Best-of-Both-Worlds {FTRL} for Linear Bandits: The Interplay of Information Acquisition, Corruption, and Geometry},
  journal = {arXiv preprint arXiv:2611.01299},
  year    = {2026},
  url     = {https://arxiv.org/abs/2611.01299}
}

@article{zimmert2021,
  author  = {Julian Zimmert and Yevgeny Seldin},
  title   = {{Tsallis-INF}: An Optimal Algorithm for Stochastic and Adversarial Bandits},
  journal = {Journal of Machine Learning Research},
  volume  = {22},
  number  = {28},
  pages   = {1--49},
  year    = {2021},
  url     = {https://jmlr.org/papers/v22/19-753.html}
}

@article{fan2025fragility,
  author  = {Lin Fan and Peter W. Glynn},
  title   = {The Fragility of Optimized Bandit Algorithms},
  journal = {Operations Research},
  volume  = {73},
  number  = {6},
  pages   = {3173--3198},
  year    = {2025},
  doi     = {10.1287/opre.2023.0283}
}

@inproceedings{jun2018,
  author    = {Kwang-Sung Jun and Lihong Li and Yuzhe Ma and Xiaojin Zhu},
  title     = {Adversarial Attacks on Stochastic Bandits},
  booktitle = {Advances in Neural Information Processing Systems},
  volume    = {31},
  year      = {2018}
}

@inproceedings{korda2013,
  author    = {Nathaniel Korda and Emilie Kaufmann and R{\'e}mi Munos},
  title     = {{Thompson} Sampling for 1-Dimensional Exponential Family Bandits},
  booktitle = {Advances in Neural Information Processing Systems},
  volume    = {26},
  year      = {2013}
}

@inproceedings{lykouris2018,
  author    = {Thodoris Lykouris and Vahab S. Mirrokni and Renato {Paes Leme}},
  title     = {Stochastic Bandits Robust to Adversarial Corruptions},
  booktitle = {Proceedings of the 50th Annual ACM SIGACT Symposium on Theory of Computing},
  year      = {2018},
  doi       = {10.1145/3188745.3188918}
}

@article{ramdas2026,
  author  = {Aaditya Ramdas},
  title   = {Asymptotically Optimal Regret in Stochastic Bandits via Log-Optimal Asymptotic {e}-Values},
  journal = {arXiv preprint arXiv:2612.15875},
  year    = {2026},
  url     = {https://arxiv.org/abs/2612.15875}
}

@inproceedings{xu2021,
  author    = {Yinglun Xu and Bhuvesh Kumar and Jacob D. Abernethy},
  title     = {Observation-Free Attacks on Stochastic Bandits},
  booktitle = {Advances in Neural Information Processing Systems},
  volume    = {34},
  year      = {2021}
}

@inproceedings{zuo2024,
  author    = {Shiliang Zuo},
  title     = {Near Optimal Adversarial Attacks on Stochastic Bandits and Defenses with Smoothed Responses},
  booktitle = {Proceedings of the 27th International Conference on Artificial Intelligence and Statistics},
  series    = {Proceedings of Machine Learning Research},
  volume    = {238},
  pages     = {2098--2106},
  year      = {2024}
}

@inproceedings{dann2023,
  author    = {Chris Dann and Chen-Yu Wei and Julian Zimmert},
  title     = {A Blackbox Approach to Best of Both Worlds in Bandits and Beyond},
  booktitle = {Proceedings of the 36th Conference on Learning Theory},
  series    = {Proceedings of Machine Learning Research},
  volume    = {195},
  pages     = {5503--5570},
  year      = {2023}
}

@inproceedings{hu2025barbat,
  author    = {Zicheng Hu and Cheng Chen},
  title     = {A Near-optimal, Scalable and Parallelizable Framework for Stochastic Bandits Robust to Adversarial Corruptions and Beyond},
  booktitle = {Advances in Neural Information Processing Systems},
  volume    = {38},
  year      = {2025}
}

@article{kaufmann2021mixture,
  author  = {Emilie Kaufmann and Wouter M. Koolen},
  title   = {Mixture Martingales Revisited with Applications to Sequential Tests and Confidence Intervals},
  journal = {Journal of Machine Learning Research},
  volume  = {22},
  number  = {246},
  pages   = {1--44},
  year    = {2021},
  url     = {https://jmlr.org/papers/v22/18-798.html}
}

@article{howard2021time,
  author  = {Steven R. Howard and Aaditya Ramdas and Jon McAuliffe and Jasjeet Sekhon},
  title   = {Time-Uniform, Nonparametric, Nonasymptotic Confidence Sequences},
  journal = {The Annals of Statistics},
  volume  = {49},
  number  = {2},
  pages   = {1055--1080},
  year    = {2021},
  doi     = {10.1214/20-AOS1991}
}
